\documentclass[10pt,twocolumn,letterpaper]{article}

\usepackage[pagenumbers]{cvpr} % To force page numbers, e.g. for an arXiv version
\usepackage{booktabs}
\usepackage{longtable}
\usepackage{comment}
\usepackage{float}
\usepackage{amsmath, amssymb}
\usepackage[skins]{tcolorbox}
\tcbuselibrary{skins}
\usepackage{graphicx}
\usepackage{forest}
\usepackage{makecell}

\usepackage[skins]{tcolorbox}
\usepackage{tikz}
\usetikzlibrary{arrows.meta} % For Stealth arrowheads
\usetikzlibrary{decorations.pathmorphing, backgrounds, calc, shapes.arrows}
\definecolor{elegantBlue}{RGB}{65, 105, 225} % Royal Blue for Head
\definecolor{elegantOrange}{RGB}{237, 125, 49} % Warm Orange for Tail
\usepackage{algorithm}
\usepackage{algpseudocode}
\newcommand{\best}[1]{\textbf{#1}}

\definecolor{cvprblue}{rgb}{0.21,0.49,0.74}
\usepackage[pagebackref,breaklinks,colorlinks,allcolors=cvprblue]{hyperref}

\def\confName{CVPR}
\def\confYear{2027}

\title{FlowSeek: Flowing with Meta-Context for Landmark-Guided Active Search in Distributionally Shifted Underwater Environments}

\author{
Xinyu Wang$^{1,*}$ \quad Anindya Sarkar$^{2,*,\dagger}$ \quad Binglin Ji$^{2}$ \\[2pt]
Ilaria Patania$^{3}$ \quad Federico Ugolini$^{4}$ \quad Yevgeniy Vorobeychik$^{2}$ \\[8pt]
{\normalsize $^{1}$Department of Electrical and Systems Engineering, Washington University in St.~Louis} \\
{\normalsize $^{2}$Department of Computer Science and Engineering, Washington University in St.~Louis} \\
{\normalsize $^{3}$Department of Archaeology, Washington University in St.~Louis} \\
{\normalsize $^{4}$Department of Cultural Heritage, University of Salento}
}

\begin{document}
\maketitle
\begingroup\renewcommand\thefootnote{}%
\footnotetext{$^{*}$ Authors made core contributions to this work.\\
$^{\dagger}$ Author led the work.}\endgroup

\begin{abstract}
Finding target objects in unknown underwater scenes within a fixed exploration budget requires a robot to reason about both where to look and how to reach the goal using short-range sensing—often in environments that differ significantly from expert-collected training data. 
We present FlowSeek, a framework comprising a landmark selection module (\textit{LSM}) and a landmark-conditioned navigation module (\textit{LCNM}). Given a target specification, the landmark selection module reasons about candidate landmarks by ranking them using a diffusion-derived relevance score that integrates target-relevance uncertainty locally around a landmark, the diffusion model's epistemic uncertainty about the landmark, spatial coverage, and path cost. 
Conditioned on the selected landmark, \textit{LCNM} employs a conditional rectified flow model to generate multiple plausible navigation trajectories. We select the optimal path via a multi-criteria feasibility evaluation—incorporating collision risk, path length, smoothness, novelty, and task progress. To mitigate performance degradation under distribution shift, we introduce two online adaptation mechanisms: an explicit observation-guided correction strategy inspired from  Doob's $h$-transform to adjust the velocity field, and an implicit meta-conditioning approach that dynamically adapts the velocity field to the evolving meta-context via an online-updated autoregressive model trained to predict environmental dynamics, ensuring robust navigation under distribution shift.
We also incorporate a re-planning and landmark re-selection mechanism triggered by distinct feasibility criteria during each online navigation step. 
Extensive empirical evaluations and ablations in a standard 3D underwater environment confirm the efficacy of each component of FlowSeek. The code and model checkpoints are publicly available at \href{link}{https://github.com/Wwxinyu/SeekFlow}.
\vspace{-4pt}

\end{abstract}    
\section*{Introduction}
\label{sec:intro}

\begin{figure}[t]
  \centering
  \includegraphics[width=\linewidth]{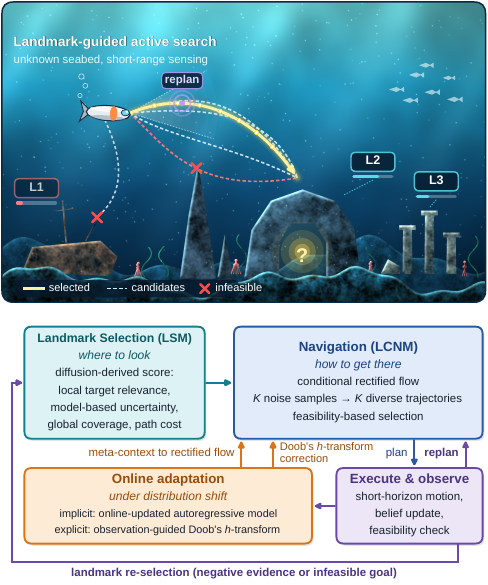}
  \vspace{-7pt}
  \caption{\textbf{FlowSeek overview.}} %The Landmark Selection Module (LSM) ranks candidate landmarks for a given target with a diffusion-derived score, and the Landmark-Conditioned Navigation Module uses a conditional rectified flow to generate $K$ diverse trajectories and executes the most feasible one. A dynamically updated autoregressive model provides meta-context to the rectified flow under distribution shift. Infeasible plans trigger local replanning, and unpromising landmarks trigger landmark re-selection.}
  \label{fig:teaser}
%\vspace{-17pt}
\end{figure}
%\vspace{-9pt}
%Locating submerged targets—such as historical shipwrecks, ancient ports, and prehistoric coastal settlements—is a foundational task in marine anthropology and underwater archaeology. Because aquatic sites preserve fragile artifacts largely immune to terrestrial decay, their discovery offers critical insights into ancient trade networks, human migration, and maritime culture. However, executing this task autonomously in unknown underwater environments requires a robot to dynamically decide where to look and how to navigate using limited short-range sensing. This challenge is profoundly amplified during real-world deployment, where robots frequently encounter severe distribution shifts relative to expert-collected training data, demanding adaptive exploration strategies capable of reasoning under uncertainty.
Locating submerged targets—such as prehistoric and historical coastal settlements, ancient ports, and historical shipwrecks—is a foundational task in underwater archaeology as their discovery offers critical insights into human migration, maritime cultures, and ancient trade networks~\cite{catsambis2011oxford}.
While the locations of certain marine sites, such as ports, are relatively predictable, most discoveries, such as prehistoric settlements and shipwrecks require extensive field operations by human divers~\cite{gregory2025using,green2016maritime} as they are dictated by ancient catastrophic events~\cite{galili2024identifying,muckelroy1978maritime,parker1984shipwrecks}.
%Although location of some aquatic sites, such as ports, might be predictable, the majority of them, requires extensive field research often in dangerous conditions for the human divers~\cite{gregory2025using,green2016maritime}~\cite{galili2024identifying,muckelroy1978maritime,parker1984shipwrecks}for discovery.
%Locating submerged targets—such as historical shipwrecks, ancient ports, and prehistoric coastal settlements—is a foundational task in marine anthropology and underwater archaeology. Because aquatic sites preserve fragile artifacts largely immune to terrestrial decay, their discovery offers critical insights into ancient trade networks, human migration, and maritime culture.
Thus, executing this task autonomously in unknown underwater environments requires a robot to dynamically decide where to look and how to navigate using limited short-range sensing. To make this complex exploration tractable, prior domain knowledge is often leveraged through known landmarks—such as geological formations, bathymetric anomalies, or historical charting cues—which provide structural clues regarding likely target locations and constrain the search space. Effectively harnessing these structural cues to coordinate exploration introduces unique challenges, particularly during real-world deployment where robots encounter severe distribution shifts relative to expert-collected training data. We refer to this problem setting as landmark-guided active search under distribution shift.

\vspace{2pt}
\noindent{}Despite the significance of landmark-guided active search, existing methodologies remain fragmented. Traditional active search approaches~\citep{jiang2017efficient,sarkar2024visual,sarkar2023partially} typically focus exclusively on target discovery and information gathering, treating low-level robot motion as a trivial subroutine rather than addressing how to reach target locations. 
Moreover, recent active localization~\citep{mi2025geoexplorer,sarkar2024gomaa} approaches typically restrict their formulation to a single static target, ignoring multi-target scenarios and failing to account for the physical infeasibility of reaching certain locations. These approaches completely omit adaptive landmark selection during online execution and the need for dynamic navigation updates to ensure safe, smooth traversal.
%Conversely, offline-to-online reinforcement learning approaches prioritize learning efficient navigation from offline expert data, thus is suitable for trajectory execution in this setting, yet they entirely overlook the active landmark selection mechanism and lack adaptive re-planning of the navigation strategy. Furthermore, these RL-based approaches do not account for the severe distribution shifts encountered during deployment in novel environments, where models trained on expert-collected offline data frequently break down.
Conversely, while recent offline-to-online reinforcement learning~\citep{lee2022offline,huang2025offline,park2025flow,xu2026uni,li2026q,dong2026value} excels at learning efficient navigation strategies from expert data, it completely omits active landmark selection and lacks adaptive path re-planning during online execution. Furthermore, these RL-based approaches fail to address the severe distribution shifts encountered in novel environments, where policies trained on static offline data frequently break down. 

\vspace{2pt}
\noindent{}While existing offline meta-RL approaches~\citep{ni2023metadiffuser,wang2024meta,mitchell2021offline,dorfman2021offline} attempt to handle environmental variations by learning adaptive policies, they fundamentally rely on having access to training data or adaptation episodes gathered within the target deployment environment itself. Consequently, these methods still require localized training or fine-tuning in the new setting, rendering them ill-equipped for truly novel scenarios. In contrast, our framework bypasses the need for environment-specific fine-tuning entirely, enabling the pre-trained policy to be deployed zero-shot in completely unseen and unknown environments while maintaining robust adaptation.

%Existing flow-based planners~\cite{liao2025diffusiondrive,xing2025goalflow,wang2026meanfuser} trained offline on expert data can generate multimodal trajectories toward a given goal, rely on a fixed model at deployment, have no mechanism to adapt online, and do not reason about which landmark to visit. These approaches choose among or fuse candidates with a module trained to imitate expert trajectories, rather than explicitly checking candidate feasibility against what the robot has actually observed. FlowSeek instead enables active landmark selection, dynamically adapting the flow online, and re-selects landmarks or triggers re-planning when plans become infeasible.
\vspace{2pt}
\noindent{}While existing flow-based planners~\cite{liao2025diffusiondrive,xing2025goalflow,wang2026meanfuser} excel at synthesizing multimodal trajectories toward a target from offline expert data, they rely on a fixed model at deployment, devoid of online adaptation and blind to strategic landmark reasoning. Furthermore, rather than rigorously evaluating candidate feasibility against the robot's real-time observations, these methods typically rely on imitation-driven modules to score or fuse trajectories. 
To bridge this gap, we propose FlowSeek, which actively selects landmarks, dynamically adapts the flow online, and triggers re-planning whenever execution plans become infeasible.
%a framework that shifts planning from a static pipeline into an active, adaptive loop.
FlowSeek couples a Landmark Selection Module (LSM)—which determines the next landmark to visit for a specified target—with a Landmark-Conditioned Navigation Module (LCNM) to plan and execute safe motion. %Rather than remaining static, FlowSeek actively selects landmarks, dynamically adapts the flow online, and triggers re-planning whenever execution plans become infeasible.
At its core, LSM introduces a novel diffusion-based reasoning strategy that transforms landmark selection into an interplay of epistemic curiosity and global efficiency. Specifically, LSM prioritizes visiting landmarks where neighboring landmarks exhibit high target-relevance variance—and where latent embedding uncertainty remains elevated, actively targeting high-information-gain frontiers. To ensure global efficiency, this epistemic curiosity is seamlessly balanced with path cost and spatial coverage. By jointly optimizing local uncertainty and global operational constraints, LSM delivers a comprehensive, principled reasoning mechanism for efficient exploration.

\vspace{2pt}
\noindent{}Given the selected landmark, the LCNM turn this semantic goal into safe, executable motion under limited sensing. LCNM generates trajectories with a conditional rectified flow model trained on expert demonstrations, %However, the inherent determinism of rectified flow stifles the stochastic exploration critical for complex environments. By sampling multiple i.i.d. Gaussian noise vectors to construct valid landmark-conditioned probability paths via flow,  we empower rectified flows to generate diverse plausible trajectories, 
and select the optimal path via a multi-criteria feasibility evaluation—incorporating collision risk, path length, smoothness, novelty, and task progress. To remain robust when the deployment environment departs from the expert training data, we introduce two synergistic online adaptation mechanisms: an explicit correction strategy leveraging an observation-guided Doob's $h$-transform to actively reshape the velocity field, and an implicit meta-conditioning approach that dynamically adapts the velocity field via an online-updated autoregressive model learned to predict environmental dynamics. %we introduce two complementary mechanism to modulate the velocity field: an online-updated autoregressive model predicts environmental dynamics, and its evolving meta-context adjusts the flow’s velocity field during execution. %Finally, at every online step, LCNM monitors feasibility and triggers local replanning or, when the current landmark proves unpromising, landmark re-selection by the LSM. This closed loop lets FlowSeek jointly decide where to search and how to get there as the environment, and the robot’s knowledge of it, changes. 
Finally, at each online step, LCNM monitors execution feasibility, triggering replanning when paths break down or signaling LSM to re-select a more promising landmark when the current target proves suboptimal. 

Our main contributions are summarized as follows:
\vspace{-10pt}
\begin{tcolorbox}[colback=gray!5!white, colframe=gray!80!gray, title={\textbf{Contributions}}]
\begin{itemize}[itemsep=2pt,topsep=0pt, leftmargin=0pt]
\item We introduce \textbf{FlowSeek}, a framework that couples a Landmark Selection Module (LSM) with a Landmark-Conditioned Navigation Module via an active replanning and landmark re-selection loop for active search under distribution shift.
\item We develop \textbf{LSM}, a novel diffusion-based reasoning mechanism that efficiently prioritizes candidate landmarks by jointly evaluating local exploratory value alongside global operational constraints.
\item We introduce in the \textbf{LCNM} a dual velocity-field modulation strategy for a conditional rectified flow: an explicit observation-guided correction inspired by Doob's $h$-transform, and an implicit meta-conditioning approach driven by an online-updated autoregressive model, jointly ensuring robust navigation under distribution shift.
\item We demonstrate through extensive experiments and ablation studies in complex 3D underwater environments that each component of FlowSeek is essential for efficient active search.

\end{itemize}
\end{tcolorbox}
%%%%%%%%%%%%%%%%%%%%%%%%%%%%%%%%%%%%%%%%%%%%%%%%%%%%%%%%%%%%%%%%%%%%%%%%%%%%%%%%%

%meta RL, MORE ACTIVE SEARCH APEPR AND APPL;ICATION OF NAVIAGATION PAPERS.
%%navigation
%%replanning 
% in this paper, we aim to develop a framework that bidge the gap of search and navigation and also addresses critical challenges like offline to online while under distribution shift in a unified manner.
% search for other papers on active perception based planning
% describe our method how we fix each challenges
%list contributions
\section*{Related Work}
\label{sec:rel}
\vspace{-5pt}
\paragraph{Active Search.}
Active search~\cite{jiang2017efficient,sarkar2024visual,sarkar2023partially,tan2025search,sarkar2025active,nguyen2024amortized} seeks to sequentially select queries to find as many members of a target class as possible under a limited budget, balancing exploration and exploitation.
These approaches decide \emph{where to search} but not \emph{how to physically get there}. In these settings, the
choice of the next region is not tied to a kinematic model or to the traversability of the path. Moreover, these approaches assume full availability of the search space. Although recent methods~\cite{malekzadeh2024active,sarkar2026diffvas,rasul2026online} address active search under partial observation, they treat low-level robot motion as a trivial subroutine rather than addressing how to reach target locations. 
Closely related, active localization agents~\citep{caicedo2015active,jiang2025multimodal,sarkar2026online,sarkar2026active,chang2024localization} learn to localize a target within a predefined search area, for example with intrinsic rewards~\cite{mi2025geoexplorer} or goal-modality-agnostic policies~\cite{sarkar2024gomaa}. Nevertheless, these methods fail to account for path feasibility (e.g., collision risks) and provide no mechanism for updating or re-selecting targets if a route is infeasible.
%FlowSeek instead couples a landmark selection module, which scores landmarks by local and global criteria, with an adaptive flow-based navigation module—employing both observation-guided explicit Doob's $h$-transform corrections and implicit meta-conditioning—alongside an active re-planning and landmark re-selection loop.
\vspace{-9pt}
\paragraph{Offline-to-Online Reinforcement Learning.}
Offline-to-online RL pretrains a policy on a fixed dataset and then fine-tunes it with a limited number of online interactions. The main difficulty is the mismatch between offline and online data, which can destabilize value estimates early in fine-tuning. Prior work addresses this with balanced replay and pessimistic Q-ensembles~\cite{lee2022offline,ghasemipour2022so}, with a unified value-learning objective constrained toward a reference policy~\cite{xu2026uni}, and with generative data augmentation that synthesizes data aligned with the online distribution~\cite{huang2025offline}. More recently, expressive flow and diffusion models have entered this setting: Flow Q-learning~\cite{park2025flow} trains a one-step flow policy to maximize the Q-value while distilling it toward a behavior-cloned flow policy, Q-learning with adjoint matching~\cite{li2026q,dong2026trust} optimizes a flow policy through the critic's action gradient, and Value Flows~\cite{dong2026value} models the full return distribution with flow matching, allowing the policy to identify uncertain states. 
These methods optimize reward on a fixed task by pre-training a policy on an offline dataset before fine-tuning it via online interaction within the same environment; however, they break down when faced with distribution shifts during online execution. Furthermore, these methods lack mechanisms for online replanning and reasoning about when to abandon a goal during execution. 
A related line of work decides \emph{when} to replan online. RDM~\cite{zhou2023adaptive} uses a diffusion planner's own likelihood of the executing plan to decide whether to repair it locally or regenerate it. However, the model stays fixed after offline training; the learned policies are deployed in the environments and task families used for training, and every replanned trajectory aims at the same given goal with no mechanism of adaptive target selection based on target feasibility. Replanning trigger also relies solely on the likelihood of a model that may not represent the current task well.

\noindent\textbf{{Flow-based Navigation Policy}}
Diffusion- and Flow-based methods have gained significant traction in robotic applications~\cite{chi2025diffusion,sheng2026mp1,zhang2025flowpolicy}. Motivated by their success, researchers have begun exploring the use of diffusion and flow matching frameworks in
end-to-end autonomous driving.
Recent flow- and diffusion-based planners show that generative models can represent multimodal trajectory distributions~\cite{li2024hydra,liao2025diffusiondrive,xing2025goalflow,wang2026meanfuser}.
For instance, MeanFuser~\cite{wang2026meanfuser} replaces discrete anchor vocabularies with
Gaussian-mixture noise and generates diverse trajectories in a single sampling step. However, these methods target a different problem than landmark-guided active search under distribution shift. First, they plan toward a given command or goal and do not decide \emph{where} to search next. Second, they are trained once on expert demonstrations and keep the model fixed at deployment, so robustness depends on how well the offline training distribution covers the deployment environment, with no mechanism to adapt online. Third, they choose among or fuse candidates with a module trained to imitate expert trajectories, rather than explicitly checking candidate feasibility against what the robot has actually observed. %In contrast, FlowSeek actively selects landmarks, adapts the flow online through meta-context driven by online-updated autoregressive model and  via an observation-guided Doob's h-transform, ranks candidates with an explicit feasibility criterion, and closes the loop with replanning and landmark re-selection.
\section*{Problem Formulation}
\label{sec:problem}

\paragraph{Setting.}
A robot searches an unknown 3D environment $\mathcal{M}$ with free space
$\mathcal{F}\subset\mathbb{R}^3$ for targets described by a query $q$. The target locations
$\mathcal{X}^\star=\{x_i^\star\}\subset\mathcal{F}$ are hidden. Starting from $r_0\in\mathcal{F}$,
the robot has a budget of $T$ steps and senses only within radius $\rho_s$. Known landmarks
$\mathcal{L}=\{(\ell_j,a_j)\}_{j=1}^{m}$, with positions $\ell_j\in\mathbb{R}^3$ and semantic
affinities $a_j$ to the query, provide prior knowledge of where targets may lie. At step $t$
the robot observes $o_t=\mathrm{Sense}(\mathcal{M},r_t;\rho_s)$ and updates its belief
$B_t=\mathrm{Update}(B_{t-1},o_t,r_t)$ over observed obstacles, free space, and visited positions;
it never has access to $\mathcal{M}$ beyond $B_t$.

\noindent\textbf{Policy.}
A policy $\pi_{\theta_t}$ maps the robot's position, belief, query, and landmarks to a
displacement command $u_t\in\mathbb{R}^3$ with $\|u_t\|_2\le\bar u$, which moves the robot to the next position:
\begin{equation}
\begin{aligned}
u_t &\sim \pi_{\theta_t}(\cdot\mid r_t,B_t,q,\mathcal{L}), \>\>\>\>
r_{t+1} = \mathrm{Exec}(r_t,u_t;\mathcal{M}).
\end{aligned}
\end{equation}
The parameters are initialized as $\theta_0$ by offline training on expert data from environments
$\mathcal{M}\sim P_{\mathrm{train}}$ and adapted online during deployment on
$\mathcal{M}\sim P_{\mathrm{test}}$.

\noindent\textbf{Objective.}
A target $x_i^\star$ is discovered once the robot comes within the verification radius $\rho_v$
of it. The set of targets discovered by step $t$ is
\begin{equation}
\mathcal{D}_t=\Big\{i:\ \min_{s\le t}\|r_s-x_i^\star\|_2\le\rho_v\Big\},
\end{equation}
and the search continues until the budget $T$ is exhausted. We maximize the success rate, the
fraction of targets found within the budget, under distribution shift:
\begin{equation}
\label{eq:sr}
\mathrm{SR}(\pi)=\mathbb{E}_{\mathcal{M}\sim P_{\mathrm{test}}}
\left[\frac{|\mathcal{D}_T|}{|\mathcal{X}^\star|}\right],
\quad P_{\mathrm{test}}\neq P_{\mathrm{train}}.
\end{equation}
\section*{Method}
\label{sec:method}
We propose a hierarchical policy $\pi=(\pi_{\mathrm{LSM}},\pi_{\mathrm{LCNM}})$ that chooses a landmark using LSM (i.e., $g_t \sim \pi_{\mathrm{LSM}}(\cdot\mid B_t,q,\mathcal{L})$) and employs LCNM to direct the agent toward it (i.e., $u_t \sim \pi_{\mathrm{LCNM}}(\cdot\mid r_t,g_t,B_t;\theta_t)$) conditioned on $g_t$.

\noindent\textbf{Landmark Selection Module}
Before moving, the robot must decide \emph{where to look}. Picking the landmark that looks most
like the target is not enough: descriptors can be ambiguous, the encoder can be unreliable, and
the best-looking landmark may be far away or redundant with one already visited. The LSM
therefore scores every unvisited landmark
$j\in\mathcal{A}_t=\{1,\dots,m\}\setminus\mathcal{V}_t$, where $\mathcal{V}_t$ is the set of
visited landmarks stored in $B_t$, along four axes (relevance, uncertainty, coverage, and cost) and returns the next landmark $g_t$.

\noindent\textbf{Relevance in a shared latent space.}
Each landmark $j$ is described by a visual descriptor $y_j$. The diffusion encoder embeds descriptors and the query, $e_j=\mathcal{E}(y_j)$ and $e_q=\mathcal{E}(q)\in\mathbb{R}^d$, and the affinity of landmark $j$ to the query is defined as their cosine similarity,
\begin{equation}
a_j=\frac{e_j^{\top}e_q}{\|e_j\|_2\,\|e_q\|_2}.
\end{equation}

\noindent\textbf{Neighborhood uncertainty.}
A single affinity score can be misleading; when neighboring landmarks disagree sharply on their relevance, it signals rapid contextual change where a direct visit resolves the highest degree of ambiguity. We define the neighborhood $\mathcal{N}_\kappa(j)$ of landmark $j$ in latent space as the $\kappa$ landmarks
$i\neq j$ with the smallest Euclidean distance $\|e_i-e_j\|_2$, and we measure disagreement as the variance of their affinities:
\begin{equation}
U^{\mathrm{loc}}_j=\frac{1}{\kappa}\sum_{i\in\mathcal{N}_\kappa(j)}\big(a_i-\bar a_j\big)^2,
\quad \bar a_j=\frac{1}{\kappa}\sum_{i\in\mathcal{N}_\kappa(j)}a_i .
\end{equation}

\noindent\textbf{Diffusion Encoder uncertainty.}
Relying solely on standard feature embeddings for landmark selection can be unreliable; if a landmark relies on an ambiguous or poorly understood feature, the model may generate overconfident yet entirely misleading representations that derail the search. To overcome this, we leverage the stochastic nature of the diffusion encoder to quantify epistemic uncertainty, measuring how drastically a landmark’s embedding fluctuates under encoding noise—where high variance directly flags unstable representations and prioritizes informative exploration.
Specifically, we draw $N_\zeta$ noise realizations $\zeta_n$, re-encode, and record the deviation
$d_j^{(n)}=\|e_j-\mathcal{E}(y_j;\zeta_n)\|_2$. The model uncertainty is the variance of these
deviations:
\begin{equation}
U^{\mathrm{dif}}_j=\frac{1}{N_\zeta}\sum_{n=1}^{N_\zeta}\big(d_j^{(n)}-\bar d_j\big)^2,
\quad \bar d_j=\frac{1}{N_\zeta}\sum_{n=1}^{N_\zeta}d_j^{(n)} .
\end{equation}
Together they define the epistemic curiosity of the landmark, which draws the robot toward both
ambiguous regions and poorly modeled landmarks:
\begin{equation}
U_j=U^{\mathrm{loc}}_j+\omega\,U^{\mathrm{dif}}_j .
\end{equation}

\noindent\textbf{Coverage.}
Curiosity alone could drive the robot to several near-identical landmarks. To overcome this, we reward landmarks that are dissimilar in latent space from every landmark already
visited, using $C_j=1$ while $\mathcal{V}_t=\emptyset$:
\begin{equation}
C_j=\min_{i\in\mathcal{V}_t}\|e_j-e_i\|_2 .
\end{equation}

\noindent\textbf{Utility and ranking.}
%We rank the unvisited landmarks by combining relevance, curiosity, and coverage into a single utility as follows. $\tau$ controls how sharply the ranking concentrates on the best candidates:
\begin{comment}
\begin{equation}
G_j=\alpha\,a_j+\beta\,U_j+\gamma\,C_j,
\end{equation}
\begin{equation}
P_t(j)=\frac{\exp(G_j/\tau)}{\sum_{i\in\mathcal{A}_t}\exp(G_i/\tau)} .
\end{equation}
\begin{equation}
P_t(j)=\mathrm{softmax}_{j\in\mathcal{A}_t}\!\Big(\frac{\alpha\,a_j+\beta\,U_j+\gamma\,C_j}{\tau}\Big).
\end{equation}
\end{comment}
We rank the unvisited landmarks by combining classifier-based relevance, local uncertainty, diffusion-based uncertainty, and coverage
into a single score:
\begin{equation}\label{eq:rule-se}
\small
P_t(j)=\mathrm{softmax}_{j\in\mathcal{A}_t}\!\Big(\frac{P_{\mathrm{CLS}}
(\hat{c}_q \mid x_j)
+ \lambda_L U_j^{\mathrm{loc}}
+ \lambda_D U_j^{\mathrm{dif}}
+ \lambda_C C_j}{\tau}\Big).
\end{equation}
Here, $x_j$ denotes the visual observation of candidate $j$, and $\hat{c}_q$ denotes the target category inferred from query $q$. The first term measures target relevance using a pretrained classifier. The local uncertainty $U_j^{\mathrm{loc}}$
captures variations among neighboring
candidate representations, whereas the diffusion uncertainty $U_j^{\mathrm{dif}}$
characterizes stochastic variations in the visual encoding. The coverage term $C_j$ encourages the selection of candidates that are distinct from those previously selected.

\noindent{}The auxiliary uncertainty representations are obtained using a Diffusion-VAE encoder, separately from the classification model. This separation allows semantic target matching and uncertainty-based candidate prioritization to contribute complementary information.

%\noindent{}Only candidates observed within the robot's field of view are considered for online selection. Candidate matching is based on predicted visual categories rather than unobserved simulator ground-truth labels.
\noindent\textbf{Path cost and Landmark selection.}
Selecting a landmark based on $P_t(j)$ is still a poor choice if reaching it consumes the budget. We therefore measure the cost $c_j=\mathrm{Cost}(r_t,\ell_j)$ (e.g., L2 distance) of moving from the current position to each landmark and normalize it over the unvisited set, with $c_{\min},c_{\max}$ its extremes and
$\epsilon>0$:
\begin{equation}
\hat c_j=\frac{c_j-c_{\min}}{c_{\max}-c_{\min}+\epsilon}.
\end{equation}
Finally, the LSM trades off the ranking against the cost and selects the landmark based on the following objective
\begin{equation}
\label{eq:se}
j^\star=\arg\max_{j\in\mathcal{A}_t}\ \eta\,P_t(j)-\mu\,\hat c_j,
\qquad g_t=\ell_{j^\star}.
\end{equation}
When the robot reaches a landmark
without finding the target, the landmark joins $\mathcal{V}_t$ and the LSM is re-invoked. Hyperparameters and implementation details are in Appendix.
\begin{figure*}[t]
  \centering
  \includegraphics[height= 10.6cm,width=0.95\textwidth]{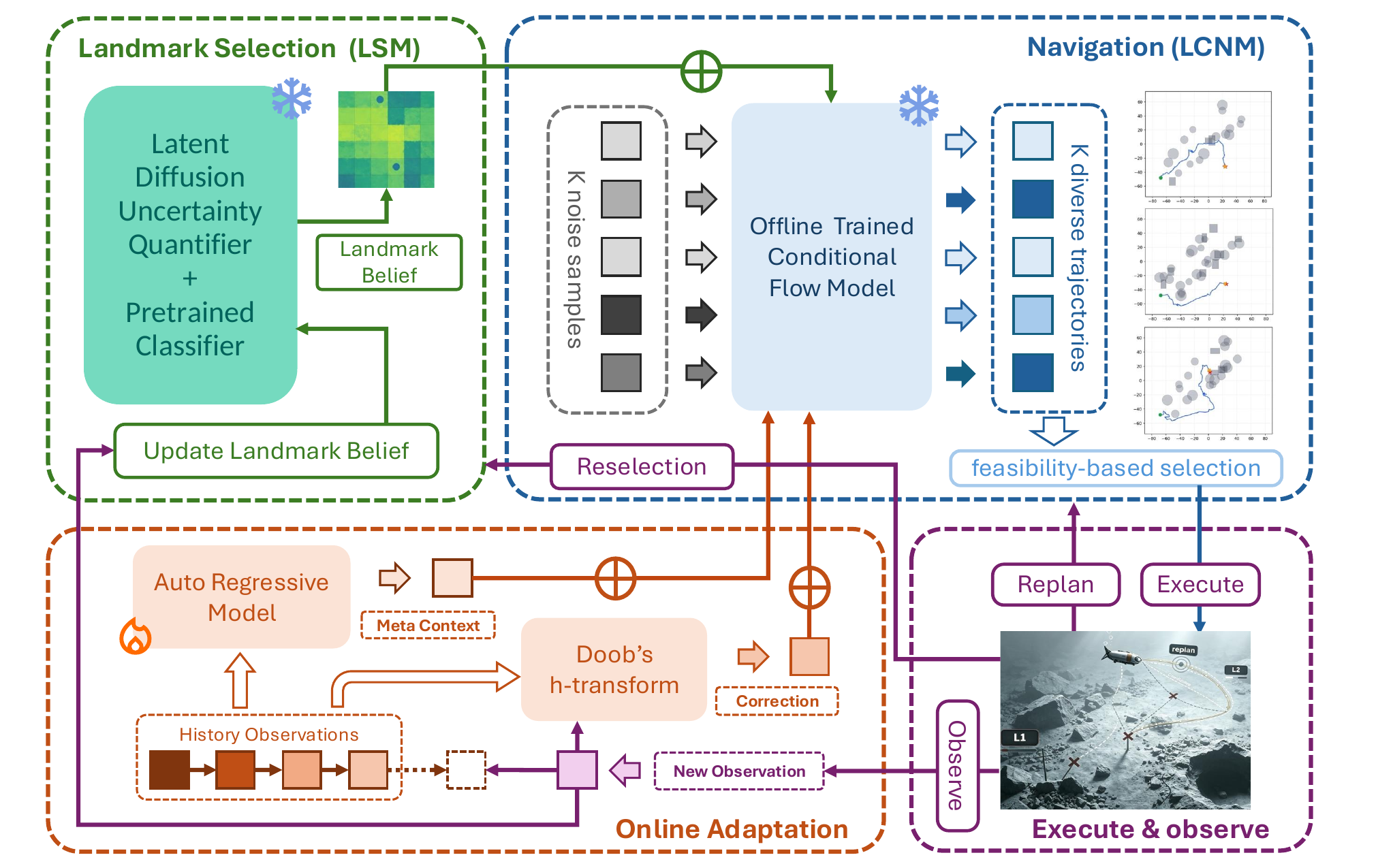}
  \caption{\textbf{FlowSeek Framework.}}
  \label{fig:my_wide_figure}
  \vspace{-8pt}
\end{figure*}
\noindent\textbf{Landmark-Conditioned Navigation Module}
Given the goal $g_t$, the robot must navigate a partially observable environment with only a localized sensory radius. To this end, we introduce LCNM, that leverages a rectified flow model to \emph{imagine} multiple complete rollout trajectories based on current beliefs, and selects the most feasible path.
%Given the landmark goal $g_t$, the robot must still get there, seeing only a short radius around itself and none of the obstacles beyond it. A planner that needs the map is out of reach, and a controller that reacts to a single frame wanders. The LCNM instead \emph{imagines} several complete routes from what the robot currently knows, keeps the one that looks most feasible, executes only its first short step, and imagines again.

\noindent\textbf{Trajectories as samples of a learned distribution.}
A trajectory $P=(p_1,\dots,p_H)\in\mathbb{R}^{H\times 3}$ consists of $H$ waypoints. We model the distribution of trajectories with a rectified flow, conditioned on $\varphi_t=\varphi(r_t,g_t,o_t)$, which integrates the information about the current position ($r_t$), the landmark goal ($g_t$), and the local observation $o_t$, and a meta-context $z_t$ that encodes the evolution of environment dynamics conditioned on the history of
recent observations. Specifically, the conditional rectified flow model learns to transport Gaussian noise
$P_0\sim\mathcal{N}(0,I)$ to an expert trajectory $P_1$ along a straight line,
\begin{equation}
P_s=(1-s)\,P_0+s\,P_1,\qquad s\in[0,1],
\end{equation}
whose constant velocity is $P_1-P_0$. A network $v_\theta$ is trained to predict this velocity
from any point on the line, given the conditions $\varphi_t$, and the meta-context $ z_t$:
\begin{equation}
\mathcal{L}(\theta)=\mathbb{E}_{P_0,P_1,s}\,\big\|v_\theta(P_s,s;\varphi_t,z_t)-(P_1-P_0)\big\|_2^2 .
\end{equation}
We assume the availability of expert trajectories $P_1$ as an offline dataset from $P_{\mathrm{train}}$, while our objective is to deploy the trained conditional flow model $v_{\theta}$ in a different environment $P_{\mathrm{test}}$. Here, s and t denote the time horizons of rectified flow and the navigation steps, respectively.

%%%%% NEED TO WRITE ABOUT ZT

\noindent{}To capture how the surroundings change as the robot moves, we summarize each local observation
$o_t$ into a low-dimensional feature $f_t$ and run an autoregressive GRU~\cite{chung2014empirical} over the last $W$ features. Its final hidden state is projected ($\mathrm{Lin}$) to the meta-context $z_t$ and also predicts the next feature, so that $z_t$ encodes the local environmental dynamics:
\begin{equation}
\begin{aligned}
\nu_i &= \mathrm{GRU}_\psi(f_i,\nu_{i-1}),\quad i=t{-}W{+}1,\dots,t,\\
z_t &= \mathrm{Lin}^{z}_\psi(\nu_t),\qquad \hat f_{t+1}=\mathrm{Lin}^{f}_\psi(\nu_t).
\end{aligned}
\end{equation}
The model is trained offline with the prediction loss $\|\hat f_{t+1}-f_{t+1}\|_2^2$ and updated
online with observed transitions, thus serving as a meta-context to the rectified flow model. This mechanism allows the rectified flow model to dynamically adapt the velocity field to the evolving dynamics of the environment under distribution shift.

\begin{comment}
To learn
what good routes look like, we collect expert routes with RRT in synthetic environments, where
the full map is used for training only, smooth and resample them to $H$ waypoints, and express
each relative to its first waypoint and rescaled by a constant $s_x$,
$\tilde P=(P-\mathbf{1}p_1^{\top})/s_x$, so that routes of different extents share one scale.
At deployment $p_1=r_t$.

\noindent\textbf{Conditioning on the goal, the surroundings, and recent dynamics.}
A good route depends on where the robot is going, what is near it, and how the environment has
been behaving. The model therefore receives a compact local condition
$\varphi_t=\varphi(r_t,g_t,o_t)$, built from the position, the landmark goal, and the nearest
observed obstacle points in $o_t$ (never the map), and a meta-context $z_t$ that summarizes
recent observations and is produced online by the autoregressive model of
Sec.~\ref{sec:adapt}.

\noindent\textbf{Conditional rectified flow.}
We model the distribution of routes with a rectified flow, which transports Gaussian noise
$P_0\sim\mathcal{N}(0,I)$ to an expert route $P_1=\tilde P$ along a straight line,
\begin{equation}
P_s=(1-s)\,P_0+s\,P_1,\qquad s\in[0,1],
\end{equation}
whose constant velocity is $P_1-P_0$. A network $v_\theta$ is trained to predict this velocity
from any point on the line, given the conditions:
\begin{equation}
\mathcal{L}(\theta)=\mathbb{E}_{P_0,P_1,s}\,\big\|v_\theta(P_s,s;\varphi,z)-(P_1-P_0)\big\|_2^2 .
\end{equation}
Because the paths are straight, few integration steps are needed at test time.

\end{comment}
\noindent\textbf{Sampling multiple candidate trajectory.}
With the conditions fixed, the flow ODE is deterministic,
leaving no room to explore alternative paths such as passing an obstacle on either side. We therefore
draw $K$ i.i.d.\ noises $P^{(k)}_{0}\sim\mathcal{N}(0,I)$ to construct valid interpolants at flow step s, i.e., $P_s^{(k)} = (1-s
)\>P^{(k)}_{0} + s\>P_1$, and integrate each with $N_s$ Euler steps of size $\Delta s=1/N_s$. Note that $P_s$ and $P_s^{(k)}$ are all valid samples from the true marginal trajectory distribution conditioned on $P_1$ at time s. Specifically, we perform the following Euler steps for $(k) \in \{1  \>\>to \>\>K\}$:
\begin{equation}
P^{(k)}_{n+1}=P^{(k)}_{n}+\Delta s\;v_\theta\big(P^{(k)}_{n},\,n\Delta s;\,\varphi_t,z_t\big),
\>\> P^{(k)}_{0}\sim\mathcal{N}(0,I).
\end{equation}
The final step produces $K$ candidates, each plausible under the expert distribution.

\noindent\textbf{Feasibility-based selection.} Plausibility under expert demonstrations does not guarantee local feasibility: only the current belief state $B_t$ captures the specific obstacles this robot has encountered. We therefore evaluate candidate trajectories against the observed obstacle points $\mathcal{O}_t \subset B_t$ alongside the robot's traversal history. Specifically, collision risk is quantified by the minimum distance to any observed obstacle, while novelty rewards waypoints that diverge from previously visited positions, preventing the robot from getting trapped in loops.
\begin{equation}
\begin{aligned}
\small
\mathrm{Risk}(P)&=\max_{j\le H}\Big[1-\tfrac{d_j}{d_{\mathrm{safe}}}\Big]_{+},\quad
d_j=\min_{o\in\mathcal{O}_t}\|p_j-o\|_2,\\
\mathrm{Nov}(P)&=\frac{1}{H}\sum_{j=1}^{H}\tanh\!\Big(\tfrac{1}{d_{\mathrm{nov}}}
\min_{i\le t}\|p_j-r_i\|_2\Big).
\end{aligned}
\end{equation}
Beyond avoiding obstacles and seeking novelty, a viable trajectory must also make steady progress toward the goal while remaining efficient and kinematically smooth. To balance these competing objectives, we define three complementary trajectory metrics: progress rewarding advancement toward the goal, length penalizing excessive detours, and smoothness discouraging abrupt steering changes, as specified below:
\begin{equation}
\begin{aligned}
\small
\mathrm{Prog}(P)&=\tanh\!\Big(\tfrac{\|r_t-g_t\|_2-\|p_H-g_t\|_2}{d_{\mathrm{prog}}}\Big),\\
\mathrm{Len}(P)&=\tanh\!\Big(\tfrac{1}{d_{\mathrm{len}}}\sum_{j=1}^{H-1}\|p_{j+1}-p_j\|_2\Big),\\
\mathrm{Smo}(P)&=\tanh\!\Big(\tfrac{1}{d_{\mathrm{smo}}}\sum_{j=2}^{H-1}\|p_{j+1}-2p_j+p_{j-1}\|_2\Big).
\end{aligned}
\end{equation}
Combined with our collision risk and novelty terms, they form the comprehensive trajectory feasibility score
\begin{equation}
\begin{aligned}
J(P)&=w_{\mathrm{p}}\,\mathrm{Prog}(P)+w_{\mathrm{n}}\,\mathrm{Nov}(P)\\
&\quad-w_{\mathrm{r}}\,\mathrm{Risk}(P)-w_{\mathrm{l}}\,\mathrm{Len}(P)-w_{\mathrm{s}}\,\mathrm{Smo}(P).
\end{aligned}
\end{equation}
Here, $d_{\mathrm{safe}}, d_{\mathrm{nov}},d_{\mathrm{prog}},d_{\mathrm{len}},d_{\mathrm{smo}}$ denote normalization scale constants, detailed further in the Appendix.

\begin{comment}
Together with progress toward the goal, path length, and smoothness, they form the feasibility
score
\begin{equation}
\begin{aligned}
J(P)&=w_{\mathrm{p}}\,\mathrm{Prog}(P)+w_{\mathrm{n}}\,\mathrm{Nov}(P)\\
&\quad-w_{\mathrm{r}}\,\mathrm{Risk}(P)-w_{\mathrm{l}}\,\mathrm{Len}(P)-w_{\mathrm{s}}\,\mathrm{Smo}(P),
\end{aligned}
\end{equation}
where $\mathrm{Prog}$ is the squashed reduction in distance to $g_t$ from $r_t$ to the last
waypoint, and $\mathrm{Len}$ and $\mathrm{Smo}$ are the path length and second-difference
roughness, squashed with $\tanh$. Candidates whose risk exceeds a threshold receive an
additional hard penalty.
\end{comment}
\noindent\textbf{Receding-horizon execution.}
The robot executes the best trajectory candidate $P^\star = P^{(k^\star)}$ (derived via $k^\star = \arg\max_k J(P^{(k)})$), retaining control until the landmark proves unpromising or re-planning is triggered by local infeasibility. Specifically, at each navigation step t, the robot moves towards an early waypoint $p^\star_{\mathrm{nxt}}$ by at most $\bar u$, and issues a displacement command $u_t \sim \pi_{\mathrm{LCNM}}$, defined as:
\begin{equation}
u_t=\mathrm{clip}_{\bar u}\big(p^\star_{\mathrm{nxt}}-r_t\big),\qquad
\mathrm{clip}_{\bar u}(d)=\min(1, \frac{\bar u}{||d||_2}) \cdot d
\end{equation}
%only partially. The robot moves toward an early waypoint $p^\star_{\mathrm{nxt}}$ by at most $\bar u$, senses again, and regenerates its routes from the new $\varphi_{t+1}$ and $z_{t+1}$:
%\begin{equation}
%u_t=\mathrm{clip}_{\bar u}\big(p^\star_{\mathrm{nxt}}-r_t\big),\qquad
%\mathrm{clip}_{\bar u}(d)=\min(1,\bar u/\|d\|_2)\,d
%\end{equation}
%with $\mathrm{clip}_{\bar u}(d)=\min(1,\bar u/\|d\|_2)\,d$. Sampling, scoring, and this step together realize $\pi_{\mathrm{LCNM}}$. When a route breaks down or the landmark proves
%unpromising, the strategy of Sec.~\ref{sec:replan} takes over. Dimensions, thresholds, and
%weights are in the supplementary.

\noindent\textbf{Triggering Criteria for Re-planning and Landmark Re-selection}
After each execution step, we evaluate the $\mathrm{Risk}$$(r_t+u_t)$. We trigger re-planning if this value crosses a threshold $\zeta$. Additionally, we revoke the landmark selection mechanism if the robot's position does not change significantly for two consecutive steps, i.e., $||r_{t+1} - r_t ||_2 < \beta$. We present the choice of $\zeta$ and $\beta$ in Appendix. 
\begin{table*}[t]
\centering
\footnotesize
\setlength{\tabcolsep}{3pt}
\renewcommand{\arraystretch}{1.0}
\caption{\textbf{Main results.} Success rate (SR, \%), mean path length ratio (MPLR), and mean collision number (MCN) for single-target and multi-target search under two exploration budgets
$300$ and $600$ (mean over $N$ seeds; std in the supplementary). All methods share the same LSM, so
landmark selection accuracy (LSA) is given in the budget headers.}
\label{tab:main}
\vspace{-9pt}
\begin{tabular*}{\textwidth}{@{}l@{\extracolsep{\fill}} ccc ccc ccc ccc@{}}
\toprule
 & \multicolumn{6}{c}{Single target} & \multicolumn{6}{c}{Multi-target} \\
\cmidrule(lr){2-7}\cmidrule(l){8-13}
 & \multicolumn{3}{c}{$300$ \,{\scriptsize(LSA 90.32)}} & \multicolumn{3}{c}{$600$ \,{\scriptsize(LSA 90.32)}}
 & \multicolumn{3}{c}{$300$ \,{\scriptsize(LSA 99.21)}} & \multicolumn{3}{c}{$600$ \,{\scriptsize(LSA 86.14)}} \\
\cmidrule(lr){2-4}\cmidrule(lr){5-7}\cmidrule(lr){8-10}\cmidrule(l){11-13}
Method & SR$\uparrow$ & MPLR$\downarrow$ & MCN$\downarrow$ & SR$\uparrow$ & MPLR$\downarrow$ & MCN$\downarrow$
       & SR$\uparrow$ & MPLR$\downarrow$ & MCN$\downarrow$ & SR$\uparrow$ & MPLR$\downarrow$ & MCN$\downarrow$ \\
\midrule
FQL~\cite{park2025flow}                & 35.00 & 1.83 & 89.28 &38.00 & 1.89 & 173.38 & 73.00 & 1.15 &95.14 & 71.00 & 1.14 & 241.57 \\
QAM~\cite{li2026q}                     & 50.00 & 1.92 & 97.58 & 55.00 & 2.59 & 195.87 & 79.00 & 1.49 & 23.13 & 88.00 & 1.55 & 38.52 \\
VF~\cite{dong2026value}                & 61.00 & 0.95 & 3.00 & 61.00 & 0.95 & 6.00 & 70.00 & 1.10 & 157.34 & 72.00 & 1.15 & 433.52 \\
%MetaDiffuser~\cite{ni2023metadiffuser} & xx.x & x.xx & x.x & xx.x & x.xx & x.x & xx.x & x.xx & x.x & xx.x & x.xx & x.x \\
CompFlow~\cite{kong2026composite}      & 87.00 & 1.89 & 20.38 & 88.00 & 1.77 & 41.57 & 93.00 & 1.07 & 28.48 & 93.00 & 1.08 & 64.48 \\
MeanFuser~\cite{wang2026meanfuser}     & 67.00 & 0.95 & 96.32 & 67.00 & 0.95 & 195.27 & 88.00 & 1.09 & 101.88 & 88.00 & 1.14 & 335.64 \\
\midrule
\textbf{FlowSeek (ours)} & \best{87.00} & \best{1.14} & \best{2.14} & \best{90.00} & \best{1.14} & \best{1.80}
                         & \best{98.00} & \best{1.55} & \best{6.50} & \best{99.00} & \best{1.69} & \best{10.12} \\
\bottomrule
\end{tabular*}
\vspace{-5pt}
\end{table*}

\noindent\textbf{Online Adaptation of the Velocity Field of Rectified Flow}
While online updates to the meta-context $z_t$ via the GRU unit enable implicit flow adaptation based on environmental dynamics, this mechanism remains blind to immediate physical interactions—such as recent collisions or successful maneuvers. Because real-world execution naturally provides this feedback for free, and a pretrained flow has no prior exposure to this specific seabed, we bridge this gap with an explicit correction mechanism. Inspired by Doob's $h$-transform, this approach reshapes the velocity field directly from execution feedback—instantly correcting $v_\theta$ without requiring retraining or access to an unknown global map.
Formally, Doob’s $h$-transform steers a reference diffusion process toward a target outcome by incorporating $\nabla\log h$ into its drift, where $h$ denotes the success probability. Adapting this principle to our setting, the pretrained flow serves as the reference and execution feedback empirically constructs $h$, using real-time success likelihoods to dynamically reshape the velocity field.
%In principle, Doob's $h$-transform steers a reference stochastic process toward a desired outcome by adding $\nabla\log h$ to its drift, where $h$ is the probability of that outcome. The analogy to our setting is direct: the pretrained flow is the reference, a successful motion is the outcome, and execution feedback tells us where success is likely. We adopt this as a design principle. Our potential $h$ is built empirically from feedback.%, and since the flow is a deterministic ODE and $h$ is not a space--time harmonic function, the correction is Doob-\emph{inspired} and not an exact $h$-transform.

\noindent\textbf{Construction of h-function from execution feedback}
Every execution step serves as an online experiment, storing position-outcome pairs $\mathcal{R}_t = \{(\gamma_j, \alpha_j)\}_{j < t}$, where $\alpha_j = +1$ for successful movements ($\gamma_j = r_{j+1}$) and $\alpha_j = -1$ for rejected attempts ($\gamma_j = r_j + u_j$). To evaluate a candidate trajectory $P$, we aggregate proximity to past successes and failures using a Gaussian kernel of bandwidth $b$. Passing this accumulated score through a sigmoid function yields our empirical success potential $\hat{h}_t(P)$:
\begin{equation}
\hat h_t(P)=\sigma\Big(\sum_{(\gamma,\alpha)\in\mathcal{R}_t}\alpha\sum_{a=1}^{H}\exp\!\Big(-\tfrac{\|p_a-\gamma\|_2^2}{2b^2}\Big)\Big).
\end{equation}
%\vspace{-5pt}
\begin{comment}
\begin{equation}
\begin{aligned}
\small
S_t(P) &= \sum_{(q,y)\in\mathcal{R}t} y \sum{a=1}^{H} \exp!\Big(-\tfrac{|p_a-q|_2^2}{2b^2}\Big), \
\hat{h}_t(P) &= \sigma\big(S_t(P)\big).
\end{aligned}
\end{equation}

\noindent\textbf{A feedback potential over routes.}
A route that passes near recorded successes should look promising, and one that passes near
recorded collisions should not. We score a candidate route $P$ with a Gaussian kernel of bandwidth $b$ around each record and squash it into a success-like potential:
\begin{equation}
\begin{aligned}
S_t(P)&=\sum_{(q,y)\in\mathcal{R}_t}y\sum_{a=1}^{H}\exp\!\Big(-\tfrac{\|p_a-q\|_2^2}{2b^2}\Big),\\
\hat h_t(P)&=\sigma\big(S_t(P)\big).
\end{aligned}
\end{equation}
\end{comment}
\noindent\textbf{Explicitly Correcting the Velocity Field from the Observation.}
Following Doob's, we correct the frozen velocity field of the rectified flow with a factor $g_t(P_n)$ as follows:
\begin{equation}
\label{eq:exp-corr}
\begin{aligned}
\small
P_{n+1}&=P_n+\Delta s\,\Big[v_\theta\big(P_n,n\Delta s;\varphi_t,z_t\big)+\lambda\,\tilde{G}_t(P_n)\Big],\\
\text{where,}\>\> \tilde{G}_t(P)&=\frac{\nabla_P\log\hat h_t(P)}{\|\nabla_P\log\hat h_t(P)\|_2+\epsilon}.
\end{aligned}
\end{equation}
In the next replanning step, we generate $K$ trajectory candidates using this corrected velocity field.

\noindent\textbf{Dual Velocity-Field Modulation.}
Together, the two mechanisms modulate the frozen flow at complementary levels: the meta-context $z_t$ acts implicitly and globally, conditioning $v_\theta$ on how the surroundings evolve, while the Doob-inspired term acts explicitly and locally, steering it where the robot has directly experienced success or failure. Both rely only on the robot's own observations and executed motions and leave pretrained velocity fixed.
\section*{Experiments and Results}
\label{sec:exp}
\noindent\textbf{Setting}
We evaluate FlowSeek in Holo-Ocean \citep{romrell2025preview}, an open-source marine robotics simulator offering realistic underwater environments with diverse sensors, agents, and features. To rigorously assess our framework, we design a comprehensive experimental suite spanning single- and multi-target scenarios across varying exploration budgets $T$ and a broad spectrum of target classes $\mathcal{C}$, including marine archaeology artifacts (detailed further in the Appendix).

\noindent\textbf{Dataset Construction}
We detail the construction of offline datasets consisting of expert trajectories across maps sampled from $P_{\mathrm{train}}$ to train the conditional flow model in the Appendix. Details regarding the test distribution $P_{\mathrm{test}}$—featuring distributional shifts in obstacle configurations and target classes—are provided in the Appendix.

\noindent\textbf{Evaluation Metrics}
To evaluate performance comprehensively, we consider several metrics that capture different aspects of the search behavior. Specifically, we report the results with \textbf{SR} (as defined in Eqn.~\ref{eq:sr}). In our problem setting, SR depends on both accurate landmark selection and the efficiency of the navigation module. Thus, we report Landmark Selection Accuracy (\textbf{LSA}) separately. To evaluate the efficacy of the LCNM module, we report the Mean Path Length Ratio (\textbf{MPLR}), defined as the ratio of our path length to that of an optimal planner (e.g., A* with full map knowledge) for successful trajectories. We additionally report the Mean Collision Number (\textbf{MCN}), averaged over all successful trajectories. 

\noindent\textbf{Baselines}
We consider several recent state-of-the-art baselines to test the impact of FlowSeek. Specifically, we compare against several offline-to-online RL approaches, such as Q Flow Learning (FQL), Value Flow (VF), Q Adjoint Matching (QAM), %an offline Meta-RL approach (i.e., Meta-Diffuser)
 and Composite Flow, which aims to address distribution shift (Comp-FLOW). Additionally, we compare against a State-of-the-art flow navigation policy for autonomous driving, i.e., MeanFuser. To ensure a fair comparison, we integrate the same LSM module across all baseline methods, isolating and evaluating the specific navigation advantages of LCNM against prior approaches.  
 \begin{table*}[t]
\centering
\footnotesize
\setlength{\tabcolsep}{3pt}
\renewcommand{\arraystretch}{1.05}
\caption{\textbf{Ablation study} (single target, budget $T{=}600$). Each row removes
one component of FlowSeek. In the left panel, the last four rows remove one term of the
feasibility score $J$; in the right panel, (first row) replaces the LSM module with a random
selection strategy; (rows 2--3) remove one criterion of the LSM ranking (its weight set to zero);
(rows 4--5) ablate the replanning and re-selection modules.}
\label{tab:ablation}
%\vspace{-5pt}
\begin{tabular*}{\textwidth}{@{}l@{\extracolsep{\fill}} cccc @{\hskip 14pt} l cccc@{}}
\toprule
\multicolumn{5}{c}{Navigation (LCNM)} & \multicolumn{5}{c}{Landmark selection and loop} \\
\cmidrule(r){1-5}\cmidrule(l){6-10}
Variant & SR$\uparrow$ & LSA$\uparrow$ & MPLR$\downarrow$ & MCN$\downarrow$ &
Variant & SR$\uparrow$ & LSA$\uparrow$ & MPLR$\downarrow$ & MCN$\downarrow$ \\
\midrule
\textbf{FlowSeek (full)} & \best{90.00} & \best{90.32} & \best{1.14} & \best{1.80} &
\textbf{FlowSeek (full)} & \best{90.00} & \best{90.32} & \best{1.14} & \best{1.80} \\
\midrule
w/o GRU update           & 85.00 & 90.32 & 1.14 & 1.23 & Random landmark        & 23.00 & 34.00 & 1.70 & 1.97 \\
w/o Doob's $h$-transform & 91.00 & 90.32 & 1.11 & 7.28 & w/o path cost  & 20.00 & 37.25 & 1.54 & 6.63 \\
Single rollout ($K{=}1$) & 24.00 & 90.32 & 8.36 & 10.99 & w/o coverage           & 20.00 & 34.21 & 1.60 & 6.70 \\
\cmidrule(r){1-5}\cmidrule(l){6-10}
w/o novelty              & 76.00 & 90.32 & 1.87 & 15.4 & w/o replanning         & 8.00 & 90.32 & 6.02 & 487.29 \\
w/o risk                 & 78.00 & 90.32 & 1.86 & 11.30 & w/o re-selection       & 5.00 & 90.32 & 4.41 & 7.24 \\
w/o length               & 78.00 & 90.32 & 2.23 & 8.20 & & & & & \\
w/o smoothness           & 78.00 & 90.32 & 2.05 & 8.10 & & & & & \\
\bottomrule
\end{tabular*}
\vspace{-4pt}
\end{table*}
\begin{figure*}[!h]
  \centering
  \includegraphics[width=0.9\textwidth]{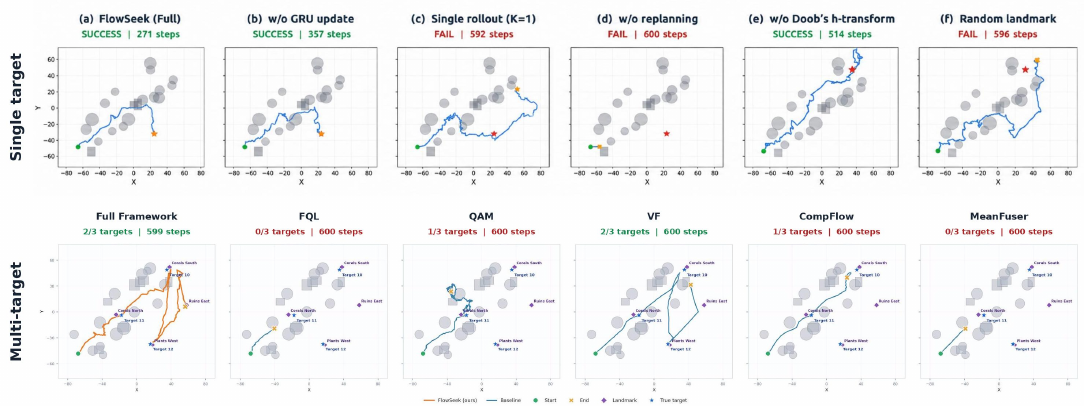}
  \caption{\textbf{Exploration visualization of FlowSeek.} (1st row) Single target search; (2nd row) multi-target search.}
  \label{fig:exploration}
  \vspace{-8pt}
\end{figure*}

\noindent\textbf{Result}
We present comparative results in Table~\ref{tab:main}, detailing mean performance across target categories for both single- and multi-target scenarios. 
Across diverse evaluation settings, FlowSeek consistently achieves superior overall performance, driven by the synergistic gains of both LSM and LCNM. High Landmark Success Accuracy (LSA) across all scenarios confirms that LSM reliably identifies optimal goal sets for efficient target discovery. Meanwhile, superior Success Rates (SR) highlight LCNM's unique efficacy in executing landmark-conditioned navigation compared to prior methods. Competitive metrics in Mean Path-Length Ratio (MPLR) and Mean Collision Number (MCN) further demonstrate that LCNM generates safe, smooth, and efficient trajectories. We next analyze the individual contribution of each component to overall framework success.
%Our empirical outcomes across diverse evaluation setting indicates that FlowSeek achieves best performance overall. We attribute the performance gain to both LSM and LCNM. As reported in the table in each evaluation setting we achieve a high LSA, which is key to overall performance gain, as high LSA implies right goal set for efficiently discovering the target. Importantly, higher SR across these settings, suggests the effectiveness of LCNM compared to prior approaches in successfully navigating to the landmark prescribed by LSM. Comparable results in terms of MPLR and MCN also highlights that LCNM not only capable of reaching to the target but also capable of generating safe and smooth plan. In the next section we analyze the effect of each component to the contribution of overall success.  

\vspace{-5pt}
\section*{Ablation Studies}
\label{sec:ablation}
We present detailed ablation study results in Table~\ref{tab:ablation}. 

\noindent{\textbf{Analysis of LCNM}} 
Next, we analyse the importance of different components of LCNM module.
\paragraph{Effect of Online GRU Update}
To evaluate the efficacy of online GRU updates during deployment, we introduce a baseline that freezes the GRU model (denoted as w/o GRU update). The resulting performance drop—specifically a decrease in SR—highlights that implicitly adapting the velocity field via an evolving representation of environmental dynamics is vital to discover the target. 

\noindent\textbf{Importance of multi-trajectory rollout and feasibility-based selection} Next, we evaluate our multi-trajectory rollout strategy against a single-proposal variant (denoted as Single rollout (K=1)). Restricting LCNM to a single trajectory causes a severe performance drop across all metrics, validating our approach: sampling multiple candidate paths via i.i.d. Gaussian noise and selecting the optimal trajectory via a multi-factor feasibility score is essential for obstacle avoidance and efficient target navigation.

\noindent\textbf{Importance of Explicit Correction via Doob's} Finally, we isolate the two adaptation mechanisms. Removing the explicit correction $\tilde{G}_t(P_n)$ of Eqn.~\ref{eq:exp-corr} (w/o Doob's $h$-transform) leaves the meta-context as the only adaptation signal: SR and MPLR remain comparable, but MCN increases significantly. We attribute this to the complementary roles of the two mechanisms. The meta-context tracks how the environment drifts, whereas the Doob-inspired correction, built from the robot's own execution feedback, steers trajectories away from where motion has failed, which is essential for safe and smooth navigation. %Removing both mechanisms (w/o GRU \& Doob) reduces the LCNM to a rectified flow trained only on offline data and degrades all metrics, confirming that dual velocity modulation is key to superior performance under distribution shift.
%\vspace{-6pt}

\noindent{\textbf{Analysis of LSM}}
Replacing LSM with a random baseline (Random landmark) causes a sharp collapse in Success Rate, proving that LSM is critical for designating effective discovery goals. Furthermore, ablating individual components from LSM's ranking score (as defined in Eqn.~\ref{eq:se}) degrades performance across the board (Table~\ref{tab:ablation}, right panel, rows 2–3), while their combination results in best overall performance. This confirms that efficient landmark selection requires global operational factors. An ablation study with the local uncertainty factor in the Appendix.
%\noindent{\textbf{Analysis of LSM}} To analyze the importance of LSM, we replace LSM with a random landmark selection strategy (denoted as Random landmark), keeping everything else the same in FlowSeek framework. We observe that the result SR drops significantly, showing that LSM is key to selecting right landmark to guide target discovery. Additionally, we analyze each factor of LSM that contributes in the final ranking of landmark selection, by removing the corresponding component from the final socre used from ranking. We observe that removing each compoennt hurts the final performance (see row2-4 in right panel of Table ~\ref{tab:ablation}, while combing each complementary factors results in the best overall performance. These results highlights that local exploratory value (model's epistemic uncertainty and target-relevance uncertainty) combined with global operational factor both are key in determining the optimal landmark.

%\vspace{-3pt}
\noindent{\textbf{Impact of re-planning/re-selection }}
We evaluate the individual contributions of active re-planning and landmark re-selection by isolating variants that remove each component. Deactivating re-planning (denoted as w/o replanning) causes a severe performance drop across all metrics, confirming its necessity when trajectories become infeasible. Similarly, removing landmark re-selection (denoted as re-selection) triggers a comparable decline, highlighting that actively updating sub-optimal landmarks is equally vital for overall success.

%\vspace{-2pt}
\noindent{\textbf{Impact of Feasibility Score Components ($J(P)$)}}
We evaluate each term's contribution to our feasibility score $J(P)$, with results summarized in the final four rows of Table~\ref{tab:ablation} (left panel). Ablating the risk factor (denoted as w/o risk) increases collision rates (MCN), while removing length or smoothness constraints (denoted as w/o length and w/o smoothness) degrades path efficiency (MPLR). Crucially, each component directly impacts the Success Rate (SR), as sub-optimal navigation guidance causes agents to exhaust their exploration budget before reaching the target. These findings underscore that every component in our scoring function is vital to FlowSeek's robust performance.

%\noindent We validate the efficacy of explicit velocity correction through Doob's h-transform by removing the $g_t(P_n)$ term, as in Eqn. 21. (denoted as w/o Doob's h-transform) reducing the velocity modulation process to rely solely on the meta-context representation that sequentially evolves as the environmental dynamics drift. The empirical observation indicates that while SR is comparable, the MPLR and MCN increase compared to FLowSeek. This result indicates that explicit velocity correction is key for safe and smooth navigation to the target. Additionally, when we remove the GRU unit from FlowSeek Framework, leaving the LCNM module to rely only on rectified flow model trained using offline data, we observe the performance drop across all evaluation metrics, indicates that online adaptation using dual velocity modulation strategy is key to achieve superior performance under distribution shift.

%\noindent Next, we analyze the effect of multiple trajectory rollout and selecting the one with the highest feasibility score. To this end, we compare the performance with a variant that always relies on single trajectory proposal for navigation. We observe that there is significant drops in performance across all the evaluation metrics, justifying the importance of sampling multiple plausible  trajectories by sampling K iid gaussian noise and selecting based on a multi-factor feasibility score to avoid obstacles and more optimal path to the target.  

%\vspace{-15pt}
\section*{Conclusion}
We introduce FlowSeek, a framework for landmark-guided active search under distribution shift. By pairing an LSM that balances local epistemic curiosity with global efficiency and an LCNM that leverages implicit meta-context adaptation and explicit Doob-inspired correction, FlowSeek actively plans, replans, and reselects landmarks. Extensive evaluations in marine environments demonstrate superior performance over strong baselines and the necessity of every component. %Future work will focus on real-world robotic deployment.

\clearpage

{
    \small
    \bibliographystyle{ieeenat_fullname}
    \bibliography{main}

@String(CVPR= {IEEE Conf. Comput. Vis. Pattern Recog.})

@String(ICCV= {Int. Conf. Comput. Vis.})

@String(AAAI = {AAAI})

@String(CVPR  = {CVPR})

@String(ICCV  = {ICCV})

@inproceedings{sarkar2024visual,
  title={A visual active search framework for geospatial exploration},
  author={Sarkar, Anindya and Lanier, Michael and Alfeld, Scott and Feng, Jiarui and Garnett, Roman and Jacobs, Nathan and Vorobeychik, Yevgeniy},
  booktitle={2024 IEEE/CVF Winter Conference on Applications of Computer Vision (WACV)},
  pages={8301--8310},
  year={2024},
  organization={IEEE}
}

@inproceedings{jiang2017efficient,
  title={Efficient nonmyopic active search},
  author={Jiang, Shali and Malkomes, Gustavo and Converse, Geoff and Shofner, Alyssa and Moseley, Benjamin and Garnett, Roman},
  booktitle={International Conference on Machine Learning},
  pages={1714--1723},
  year={2017},
  organization={PMLR}
}

@article{sarkar2023partially,
  title={A partially-supervised reinforcement learning framework for visual active search},
  author={Sarkar, Anindya and Jacobs, Nathan and Vorobeychik, Yevgeniy},
  journal={Advances in Neural Information Processing Systems},
  volume={36},
  pages={12245--12270},
  year={2023}
}

@article{sarkar2024gomaa,
  title={Gomaa-geo: Goal modality agnostic active geo-localization},
  author={Sarkar, Anindya and Sastry, Srikumar and Pirinen, Aleksis and Zhang, Chongjie and Jacobs, Nathan and Vorobeychik, Yevgeniy},
  journal={Advances in Neural Information Processing Systems},
  volume={37},
  pages={104934--104964},
  year={2024}
}

@inproceedings{mi2025geoexplorer,
  title={GeoExplorer: Active Geo-localization with Curiosity-Driven Exploration},
  author={Mi, Li and B{\'e}chaz, Manon and Chen, Zeming and Bosselut, Antoine and Tuia, Devis},
  booktitle={2025 IEEE/CVF International Conference on Computer Vision (ICCV)},
  pages={6122--6131},
  year={2025},
  organization={IEEE}
}

@article{park2025flow,
  title={Flow q-learning},
  author={Park, Seohong and Li, Qiyang and Levine, Sergey},
  journal={arXiv preprint arXiv:2502.02538},
  year={2025}
}

@article{li2026q,
  title={Q-learning with adjoint matching},
  author={Li, Qiyang and Levine, Sergey},
  journal={arXiv preprint arXiv:2601.14234},
  year={2026}
}

@inproceedings{dong2026value,
  title={Value flows},
  author={Dong, Perry and Zheng, Chongyi and Finn, Chelsea and Sadigh, Dorsa and Eysenbach, Benjamin},
  booktitle={International Conference on Learning Representations},
  volume={2026},
  pages={128614--128646},
  year={2026}
}

@inproceedings{lee2022offline,
  title={Offline-to-online reinforcement learning via balanced replay and pessimistic q-ensemble},
  author={Lee, Seunghyun and Seo, Younggyo and Lee, Kimin and Abbeel, Pieter and Shin, Jinwoo},
  booktitle={Conference on Robot Learning},
  pages={1702--1712},
  year={2022},
  organization={PMLR}
}

@article{huang2025offline,
  title={Offline-to-online reinforcement learning with classifier-free diffusion generation},
  author={Huang, Xiao and Liu, Xu and Zhang, Enze and Yu, Tong and Li, Shuai},
  journal={arXiv preprint arXiv:2508.06806},
  year={2025}
}

@article{xu2026uni,
  title={Uni-rl: Unifying online and offline rl via implicit value regularization},
  author={Xu, Haoran and Mao, Liyuan and Jin, Hui and Zhang, Weinan and Zhan, Xianyuan and Zhang, Amy},
  journal={Advances in Neural Information Processing Systems},
  volume={38},
  pages={133162--133187},
  year={2026}
}

@inproceedings{ni2023metadiffuser,
  title={Metadiffuser: Diffusion model as conditional planner for offline meta-rl},
  author={Ni, Fei and Hao, Jianye and Mu, Yao and Yuan, Yifu and Zheng, Yan and Wang, Bin and Liang, Zhixuan},
  booktitle={International Conference on Machine Learning},
  pages={26087--26105},
  year={2023},
  organization={PMLR}
}

@article{wang2024meta,
  title={Meta-DT: Offline meta-RL as conditional sequence modeling with world model disentanglement},
  author={Wang, Zhi and Zhang, Li and Wu, Wenhao and Zhu, Yuanheng and Zhao, Dongbin and Chen, Chunlin},
  journal={Advances in Neural Information Processing Systems},
  volume={37},
  pages={44845--44870},
  year={2024}
}

@inproceedings{mitchell2021offline,
  title={Offline meta-reinforcement learning with advantage weighting},
  author={Mitchell, Eric and Rafailov, Rafael and Peng, Xue Bin and Levine, Sergey and Finn, Chelsea},
  booktitle={International Conference on Machine Learning},
  pages={7780--7791},
  year={2021},
  organization={PMLR}
}

@article{dorfman2021offline,
  title={Offline Meta Reinforcement Learning--Identifiability Challenges and Effective Data Collection Strategies},
  author={Dorfman, Ron and Shenfeld, Idan and Tamar, Aviv},
  journal={Advances in Neural Information Processing Systems},
  volume={34},
  pages={4607--4618},
  year={2021}
}

@inproceedings{wang2026meanfuser,
  title={Meanfuser: Fast one-step multi-modal trajectory generation and adaptive reconstruction via meanflow for end-to-end autonomous driving},
  author={Wang, Junli and Zheng, Yinan and Liu, Xueyi and Xing, Zebin and Li, Pengfei and Ma, Kun and Ye, Hangjun and Chen, Guang and Li, Guang and Chen, Long and others},
  booktitle={Proceedings of the IEEE/CVF Conference on Computer Vision and Pattern Recognition},
  pages={17884--17893},
  year={2026}
}

@inproceedings{xing2025goalflow,
  title={Goalflow: Goal-driven flow matching for multimodal trajectories generation in end-to-end autonomous driving},
  author={Xing, Zebin and Zhang, Xingyu and Hu, Yang and Jiang, Bo and He, Tong and Zhang, Qian and Long, Xiaoxiao and Yin, Wei},
  booktitle={2025 IEEE/CVF Conference on Computer Vision and Pattern Recognition (CVPR)},
  pages={1602--1611},
  year={2025},
  organization={IEEE}
}

@inproceedings{liao2025diffusiondrive,
  title={Diffusiondrive: Truncated diffusion model for end-to-end autonomous driving},
  author={Liao, Bencheng and Chen, Shaoyu and Yin, Haoran and Jiang, Bo and Wang, Cheng and Yan, Sixu and Zhang, Xinbang and Li, Xiangyu and Zhang, Ying and Zhang, Qian and others},
  booktitle={2025 IEEE/CVF Conference on Computer Vision and Pattern Recognition (CVPR)},
  pages={12037--12047},
  year={2025},
  organization={IEEE}
}

@article{li2024hydra,
  title={Hydra-mdp: End-to-end multimodal planning with multi-target hydra-distillation},
  author={Li, Zhenxin and Li, Kailin and Wang, Shihao and Lan, Shiyi and Yu, Zhiding and Ji, Yishen and Li, Zhiqi and Zhu, Ziyue and Kautz, Jan and Wu, Zuxuan and others},
  journal={arXiv preprint arXiv:2406.06978},
  year={2024}
}

@article{chi2025diffusion,
  title={Diffusion policy: Visuomotor policy learning via action diffusion},
  author={Chi, Cheng and Xu, Zhenjia and Feng, Siyuan and Cousineau, Eric and Du, Yilun and Burchfiel, Benjamin and Tedrake, Russ and Song, Shuran},
  journal={The International Journal of Robotics Research},
  volume={44},
  number={10-11},
  pages={1684--1704},
  year={2025},
  publisher={Sage Publications, Sage UK: London, England}
}

@inproceedings{sheng2026mp1,
  title={Mp1: Meanflow tames policy learning in 1-step for robotic manipulation},
  author={Sheng, Juyi and Wang, Ziyi and Li, Peiming and Liu, Mengyuan},
  booktitle={Proceedings of the AAAI Conference on Artificial Intelligence},
  volume={40},
  number={22},
  pages={18532--18539},
  year={2026}
}

@inproceedings{zhang2025flowpolicy,
  title={Flowpolicy: Enabling fast and robust 3d flow-based policy via consistency flow matching for robot manipulation},
  author={Zhang, Qinglun and Liu, Zhen and Fan, Haoqiang and Liu, Guanghui and Zeng, Bing and Liu, Shuaicheng},
  booktitle={Proceedings of the AAAI Conference on Artificial Intelligence},
  volume={39},
  number={14},
  pages={14754--14762},
  year={2025}
}

@article{ghasemipour2022so,
  title={Why so pessimistic? estimating uncertainties for offline rl through ensembles, and why their independence matters},
  author={Ghasemipour, Kamyar and Gu, Shixiang Shane and Nachum, Ofir},
  journal={Advances in Neural Information Processing Systems},
  volume={35},
  pages={18267--18281},
  year={2022}
}

@article{dong2026trust,
  title={Trust Region Q Adjoint Matching},
  author={Dong, Yonghoon and Lee, Kyungmin and Kim, Changyeon and Kim, Jaehyuk and Shin, Jinwoo},
  journal={arXiv preprint arXiv:2605.27079},
  year={2026}
}

@article{chung2014empirical,
  title={Empirical evaluation of gated recurrent neural networks on sequence modeling},
  author={Chung, Junyoung and Gulcehre, Caglar and Cho, KyungHyun and Bengio, Yoshua},
  journal={arXiv preprint arXiv:1412.3555},
  year={2014}
}

@article{tan2025search,
  title={Search-tta: A multimodal test-time adaptation framework for visual search in the wild},
  author={Tan, Derek Ming Siang and Liu, Boyang and Raj, Alok and Ang, Qi Xuan and Dai, Weiheng and Duhan, Tanishq and Chiun, Jimmy and Cao, Yuhong and Shkurti, Florian and Sartoretti, Guillaume and others},
  journal={arXiv preprint arXiv:2505.11350},
  year={2025}
}

@inproceedings{sarkar2025active,
  title={Active geospatial search for efficient tenant eviction outreach},
  author={Sarkar, Anindya and DiChristofano, Alex and Das, Sanmay and Fowler, Patrick J and Jacobs, Nathan and Vorobeychik, Yevgeniy},
  booktitle={Proceedings of the AAAI conference on artificial intelligence},
  volume={39},
  number={27},
  pages={28340--28348},
  year={2025}
}

@inproceedings{sarkar2026diffvas,
  title={DiffVAS: Diffusion-Guided Visual Active Search in Partially Observable Environments},
  author={Sarkar, Anindya and Sastry, Srikumar and Pirinen, Aleksis and Jacobs, Nathan and Vorobeychik, Yevgeniy},
  booktitle={Proc. of the 25th International Conference on Autonomous Agents and Multiagent Systems},
  pages={791--799},
  year={2026}
}

@article{malekzadeh2024active,
  title={Active inference and reinforcement learning: A unified inference on continuous state and action spaces under partial observability},
  author={Malekzadeh, Parvin and Plataniotis, Konstantinos N},
  journal={Neural Computation},
  volume={36},
  number={10},
  pages={2073--2135},
  year={2024},
  publisher={MIT Press, 255 Main Street, 9th Floor, Cambridge, Massachusetts 02142, USA~…}
}

@article{rasul2026online,
  title={Online Planning for Sparse Ground Target Search from a High-Altitude UAV under Partial Observability},
  author={Rasul, Ashik E and Yoon, Hyung-Jin},
  journal={arXiv preprint arXiv:2610.01067},
  year={2026}
}

@inproceedings{caicedo2015active,
  title={Active object localization with deep reinforcement learning},
  author={Caicedo, Juan C and Lazebnik, Svetlana},
  booktitle={Proceedings of the IEEE international conference on computer vision},
  pages={2488--2496},
  year={2015}
}

@inproceedings{jiang2025multimodal,
  title={Multimodal llm guided exploration and active mapping using fisher information},
  author={Jiang, Wen and Lei, Boshu and Ashton, Katrina and Daniilidis, Kostas},
  booktitle={2025 IEEE/CVF International Conference on Computer Vision (ICCV)},
  pages={5392--5404},
  year={2025},
  organization={IEEE}
}

@inproceedings{chang2024localization,
  title={Do localization methods actually localize memorized data in LLMs? a tale of two benchmarks},
  author={Chang, Ting-Yun and Thomason, Jesse and Jia, Robin},
  booktitle={Proceedings of the 2024 Conference of the North American Chapter of the Association for Computational Linguistics: Human Language Technologies (Volume 1: Long Papers)},
  pages={3190--3211},
  year={2024}
}

@inproceedings{finn2017model,
  title={Model-agnostic meta-learning for fast adaptation of deep networks},
  author={Finn, Chelsea and Abbeel, Pieter and Levine, Sergey},
  booktitle={International conference on machine learning},
  pages={1126--1135},
  year={2017},
  organization={PMLR}
}

@article{duan2016rl,
  title={Rl $RL^{2}$: Fast reinforcement learning via slow reinforcement learning},
  author={Duan, Yan and Schulman, John and Chen, Xi and Bartlett, Peter L and Sutskever, Ilya and Abbeel, Pieter},
  journal={arXiv preprint arXiv:1611.02779},
  year={2016}
}

@inproceedings{rakelly2019efficient,
  title={Efficient off-policy meta-reinforcement learning via probabilistic context variables},
  author={Rakelly, Kate and Zhou, Aurick and Finn, Chelsea and Levine, Sergey and Quillen, Deirdre},
  booktitle={International conference on machine learning},
  pages={5331--5340},
  year={2019},
  organization={PMLR}
}

@article{zintgraf2019varibad,
  title={Varibad: A very good method for bayes-adaptive deep rl via meta-learning},
  author={Zintgraf, Luisa and Shiarlis, Kyriacos and Igl, Maximilian and Schulze, Sebastian and Gal, Yarin and Hofmann, Katja and Whiteson, Shimon},
  journal={arXiv preprint arXiv:1910.08348},
  year={2019}
}

@article{zhou2023adaptive,
  title={Adaptive online replanning with diffusion models},
  author={Zhou, Siyuan and Du, Yilun and Zhang, Shun and Xu, Mengdi and Shen, Yikang and Xiao, Wei and Yeung, Dit-Yan and Gan, Chuang},
  journal={Advances in Neural Information Processing Systems},
  volume={36},
  pages={44000--44016},
  year={2023}
}

@article{romrell2025preview,
  title={A Preview of HoloOcean 2.0},
  author={Romrell, Blake and Austin, Abigail and Meyers, Braden and Anderson, Ryan and Noh, Carter and Mangelson, Joshua G},
  journal={arXiv preprint arXiv:2510.06160},
  year={2025}
}

@article{kong2026composite,
  title={Composite flow matching for reinforcement learning with shifted-dynamics data},
  author={Kong, Lingkai and Wang, Haichuan and Wang, Tonghan and Xiong, Guojun and Tambe, Milind},
  journal={Advances in Neural Information Processing Systems},
  volume={38},
  pages={92500--92541},
  year={2026}
}

@book{catsambis2011oxford,
  title={The Oxford handbook of maritime archaeology},
  author={Catsambis, Alexis and Ford, Ben and Hamilton, Donny L},
  year={2011},
  publisher={Oxford University Press}
}

@article{galili2024identifying,
  title={Identifying anthropogenic versus natural submerged prehistoric landscapes: Two case studies from the Sicilian channel},
  author={Galili, Ehud and Horwitz, Liora Kolska and Patania, Ilaria and Bar, Amir and Ogloblin Ramirez, Isaac},
  journal={Journal of Marine Science and Engineering},
  volume={12},
  number={11},
  pages={1981},
  year={2024},
  publisher={MDPI}
}

@book{muckelroy1978maritime,
  title={Maritime archaeology},
  author={Muckelroy, Keith},
  year={1978},
  publisher={Cambridge University Press}
}

@article{parker1984shipwrecks,
  title={Shipwrecks and ancient trade in the Mediterranean},
  author={Parker, AJ},
  year={1984},
  publisher={Archaeological Review from Cambridge}
}

@article{gregory2025using,
  title={Using open-data portals, remote sensing and computational modelling to investigate historic wreck sites and their environments: 45 Years on from Muckelroy},
  author={Gregory, David and Dam, Mogens and Majcher, Jan and Matthiesen, Henning and Andersen, Gert Normann and Quinn, Rory},
  journal={International Journal of Nautical Archaeology},
  volume={54},
  number={1},
  pages={87--104},
  year={2025},
  publisher={Taylor \& Francis}
}

@book{green2016maritime,
  title={Maritime archaeology: a technical handbook},
  author={Green, Jeremy},
  year={2016},
  publisher={Taylor \& Francis}
}

@article{sarkar2026online,
  title={Online Feedback Efficient Active Target Discovery in Partially Observable Environments},
  author={Sarkar, Anindya and Ji, Binglin and Vorobeychik, Yevgeniy},
  journal={Advances in Neural Information Processing Systems},
  volume={38},
  pages={160003--160040},
  year={2026}
}

@article{sarkar2026active,
  title={Active Target Discovery under Uninformative Priors: The Power of Permanent and Transient Memory},
  author={Sarkar, Anindya and Ji, Binglin and Vorobeychik, Yevgeniy},
  journal={Advances in Neural Information Processing Systems},
  volume={38},
  pages={64560--64598},
  year={2026}
}

@article{nguyen2024amortized,
  title={Amortized nonmyopic active search via deep imitation learning},
  author={Nguyen, Quan and Sarkar, Anindya and Garnett, Roman},
  journal={arXiv preprint arXiv:2405.15031},
  year={2024}
}
}
\newcounter{mainpages}
\setcounter{mainpages}{\value{page}}
\clearpage
\maketitlesupplementary

\section*{Dataset Construction}
\label{sec:data}

We construct our evaluation benchmark by combining
the UIIS10K underwater image dataset with a
three-dimensional navigation environment in Holo-Ocean.
The benchmark supports both visual target recognition
and landmark-guided active search under partial
observability. It consists of underwater images,
target categories, landmark categories, target-landmark
association statistics, and simulated navigation
scenarios.

\paragraph{Visual Dataset.}
We organize the underwater images into five target
categories: fish, mollusk, garbage, human, and reptiles.
The images are divided into training, validation, and
test subsets. The resulting dataset contains 2,859
training images, 318 validation images, and 785 test
images. Additionally, two query images are selected
for each target category to construct a query bank.

\noindent{}For target recognition, we employ a pretrained
DINOv2-small encoder to extract visual representations.
A supervised five-class logistic regression classifier
is trained on features extracted from the training
images. Given a query image $q$, the classifier
predicts its target category $\hat{c}_q$. The same
feature extraction and classification pipeline is
applied to observed target candidates, providing
class probabilities for subsequent target matching
and candidate ranking.

\paragraph{Landmark Construction.}
We consider three underwater landmark categories:
corals, ruins, and plants. These landmarks provide
spatial reference points for organizing the search
process. Each simulated scenario specifies the
three-dimensional coordinates and category of its
landmark instances. Landmark positions are assumed
known to the search agent, whereas target locations
remain unknown during execution.

\noindent{}To characterize semantic relationships between
targets and landmarks, we construct a target-landmark
association table using image-level co-occurrence
statistics from UIIS10K. For a target category $c$
and landmark category $l$, the association is
estimated as
\begin{equation}
    P(c \mid l)
    = \frac{N(c,l)}{N(l)},
\end{equation}
where $N(c,l)$ denotes the number of images
containing both categories and $N(l)$ denotes
the number of images containing landmark category
$l$. These statistics provide semantic priors
for landmark-guided search rather than direct
estimates of three-dimensional target distances.

\paragraph{Navigation Data.}
We construct three-dimensional navigation tasks
with different obstacle configurations and
landmark arrangements. The navigation module
is trained using offline expert trajectories
sampled from the training environment distribution.
Each trajectory consists of a sequence of $H$
three-dimensional waypoints,
\begin{equation}
    P = (p_1, \ldots, p_H) \in \mathbb{R}^{H \times 3},
    \qquad p_i \in \mathbb{R}^3.
\end{equation}
These trajectories provide supervision for the
conditional rectified flow model.

\noindent{}During online execution, the robot only observes
its local surroundings through a limited field
of view (FoV). The complete obstacle map and
unobserved target locations are not provided
to the navigation policy. The agent instead
updates its environmental context from local
observations and execution history, generating
and evaluating candidate trajectories toward
the currently selected landmark.

\noindent\paragraph{Distribution Shift Modeling}

We introduce distribution shifts through variations in
three-dimensional obstacle geometry and local
traversability. The offline navigation training
distribution consists of four environment profiles:
\textit{sparse}, \textit{dense},
\textit{dense-to-sparse}, and
\textit{sparse-to-dense}. These profiles represent
different obstacle densities and transitions between
regions with distinct geometric constraints.

\noindent{}For each training profile, collision-free start and
goal positions are sampled within the environment.
A rapidly exploring random tree (RRT) planner generates
feasible paths using the complete training map.
The resulting paths are shortened through
collision-checked shortcuts and resampled into
fixed-horizon trajectory segments. Each segment
is verified to be collision-free before inclusion
in the training dataset.

\noindent{}To capture changes in local environmental conditions,
To capture changes in local environmental conditions,
we additionally construct a context signal (CS) from
recent traversability observations. Specifically, the
local traversability ratio is estimated within a sensing
radius of 11.5 using spatial probes. For a history
window of $W=10$ observations, the context signal
is defined as
\begin{equation}
    \mathrm{CS}_t =
    \left[
        \frac{1}{W}\sum_{j=t-W+1}^{t}\chi_j,\;
        \operatorname{Std}(\chi_{t-W+1},\ldots,\chi_t)
    \right],
\end{equation}
where $\chi_j$ denotes the locally estimated
traversability ratio at navigation step $j$.
At the beginning of a trajectory, the earliest
available estimate is repeated to obtain a
fixed-length window.

\noindent{}During evaluation, we use randomly generated
three-dimensional environments with previously
unseen obstacle arrangements. These environments
differ from the fixed training profiles in
obstacle placement and local navigability,
producing a distribution shift between
$P_{\mathrm{train}}$ and $P_{\mathrm{test}}$.

\noindent{}The pretrained flow model is not retrained
using complete trajectories from the test
environment. Instead, the agent adapts its
behavior using online observations, updated
environmental context, and execution feedback.
This setting evaluates whether FlowSeek can
maintain effective navigation when encountering
geometric configurations absent from its
offline demonstrations.

\noindent\paragraph{Target Class Details}

We consider five underwater target categories
from UIIS10K: \textit{fish}, \textit{mollusk},
\textit{garbage}, \textit{human}, and
\textit{reptiles}. Three landmark categories,
\textit{corals}, \textit{ruins}, and
\textit{plants}, provide semantic reference
points for active search.

\noindent{}Target recognition is performed using
DINOv2-small visual representations.
We extract the CLS-token embedding from the
pretrained encoder and train a logistic
regression classifier to estimate class
probabilities. The query and observed
candidates are processed using the same
target-category vocabulary.

\paragraph{Role of the classifier in Landmark Selection Criterion}
%\paragraph{Target Candidate Scoring.} 
We rank unobserved landmark candidates by combining
DINOv2-based relevance score (i.e., the classifier), local uncertainty, diffusion-based uncertainty, and coverage into a single score $P_t(j)$. To analyze the importance of the classifier score in the final ranking strategy, we remove the term $P_{\mathrm{CLS}}
(\hat{c}_q \mid x_j)$ from $P_t(j)$ as defined in~\cref{eq:rule-se}, and keep everything else same as in FlowSeek. We report the outcome in Table~\ref{tab:diffvae}. We observe that by 
\begin{table}[h]
\centering
\footnotesize
\setlength{\tabcolsep}{4pt}
\renewcommand{\arraystretch}{1.1}
\caption{\textbf{Removing $P_{\mathrm{CLS}}
(\hat{c}_q \mid x_j)$ from $P_t(j)$} (single target, budget
$T{=}600$).}
\label{tab:diffvae}
\begin{tabular}{@{}l cccc@{}}
\toprule
Variant & SR (\%)$\uparrow$ & LSA (\%)$\uparrow$ & MPLR$\downarrow$ & MCN$\downarrow$ \\
\midrule
\textbf{FlowSeek (full)} & \textbf{90.00} & \textbf{90.32} & \textbf{1.14} & \textbf{1.80} \\
w/o DINO-v2 classifier       & 13.33 & 70.57 & 1.65 & 13.49 \\
\bottomrule
\end{tabular}
\end{table}
removing the DINOv2 target-category prediction score from the final landmark ranking score $P_t(j)$ causes a drastic drop in SR, which in turn degrades performance across all remaining navigation metrics. This confirms that uncertainty-based selection alone is insufficient for accurate landmark selection and affects navigation performance.
%\begin{equation}
%\begin{aligned}
%S_i^{\mathrm{target}}
%=&\ P_{\mathrm{DINOv2}}
%(\hat{c}_q \mid x_i) \\
%&+ \lambda_L U_i^{\mathrm{loc}}
%+ \lambda_D U_i^{\mathrm{dif}}
%+ \lambda_C C_i.
%\end{aligned}
%\end{equation}
%\begin{equation}
%P_t(j)=\mathrm{softmax}_{j\in\mathcal{A}_t}\!\Big(\frac{\alpha\,a_j+\beta\,U_j+\gamma\,C_j}{\tau}\Big).
%\end{equation}
%Here, $x_i$ denotes the visual observation of candidate $i$, and $\hat{c}_q$ denotes the target category inferred from query $q$. The first term measures target relevance using the DINOv2-based classifier.

%\noindent{}We discuss the proposed ranking objective in the Method section. The local uncertainty $U_i^{\mathrm{loc}}$
%captures variations among neighboring
%candidate representations, whereas the
%diffusion uncertainty $U_i^{\mathrm{dif}}$
%characterizes stochastic variations in
%the visual encoding. The coverage term
%$C_i$ encourages the selection of
%candidates that are distinct from those previously selected.

%\noindent{}The auxiliary uncertainty representations are obtained using a Diffusion-VAE encoder, separately from the DINOv2 classification model. This separation allows semantic target matching and uncertainty-based candidate prioritization to contribute complementary information.

%\noindent{}Only candidates observed within the robot's field of view are considered for online selection. Candidate matching is based on predicted visual categories rather than unobserved simulator ground-truth labels.

\section*{Additional Comparisons and Ablation Studies}
\label{sec:additional_experiments}

In this section, we provide additional qualitative
results to complement the quantitative evaluations
presented in the main paper. Specifically, we present more trajectory visualizations of FlowSeek in both single-target and multi-target search scenarios. These examples offer a more detailed view of the interaction between landmark selection, trajectory generation, and online replanning during underwater active search.

\begin{figure*}[!h]
  \centering
  \includegraphics[width=\textwidth]{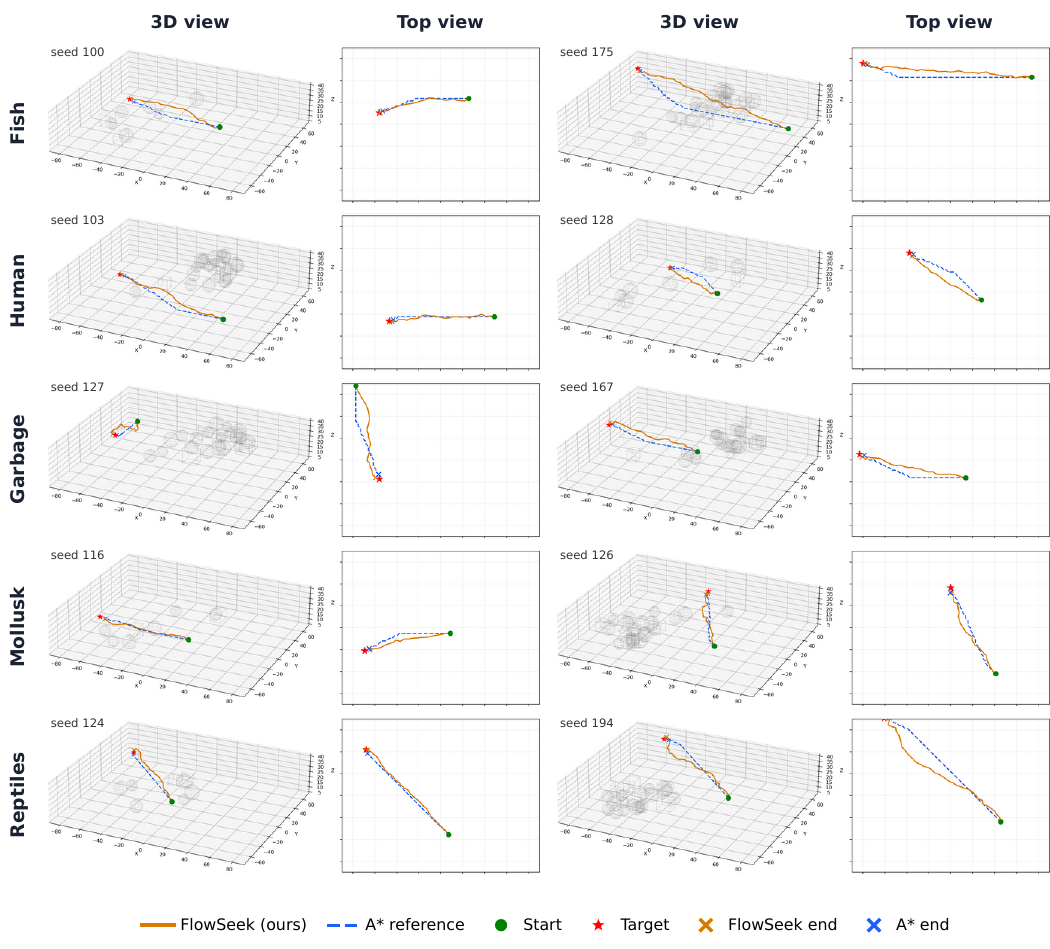}
  \caption{\textbf{Single-target results.} Each row is a target category; for two random seeds we show a 3D view (obstacles as wireframes) and a top view. FlowSeek (orange) closely follows the
  A* reference path (dashed blue) computed with full map knowledge. Target locations are shown for evaluation only.}
  \label{fig:supp_single}
\end{figure*}

\paragraph{Additional Single-Target Trajectories.}
We provide additional examples of single-target search in Fig.~\ref{fig:supp_single}, where the objective is to locate a target within a fixed exploration budget. FlowSeek first selects a promising landmark through the landmark
selection module (LSM), and subsequently generates candidate navigation trajectories using the landmark-conditioned navigation module (LCNM).

\noindent{}During execution, the robot continuously updates its local observations and adjusts its trajectory when necessary. These visualizations illustrate the complete search process, including landmark selection, trajectory execution, and target
discovery.

% ==============================================
% FIGURE S1: SINGLE-TARGET TRAJECTORIES
% Insert 3--5 FlowSeek trajectory images here.
% ==============================================

\begin{figure*}[!h]
  \centering
  \includegraphics[width=\textwidth]{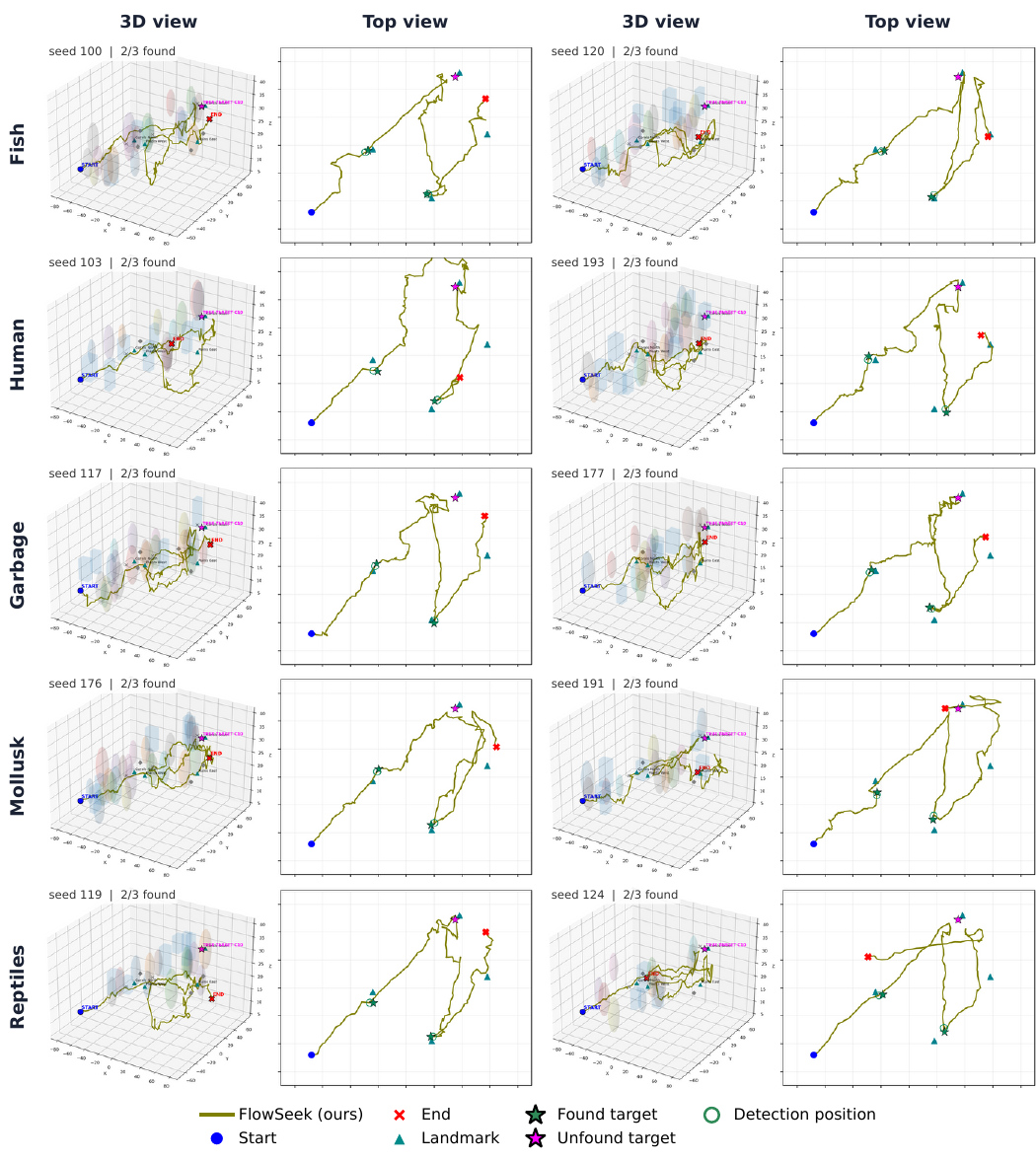}
  \caption{\textbf{Multi-target results} (three targets). FlowSeek's path, the landmarks, the targets it found (green stars) and the ones it did not find (magenta stars) are shown for two random seeds per target category. The exploration budget is set to $T=600$ steps.}
  \label{fig:supp_multi}
\end{figure*}

\paragraph{Additional Multi-Target Trajectories.}
We further present additional examples of multi-target search in Fig.~\ref{fig:supp_multi}, in which the robot aims to discover multiple targets under a shared
exploration budget. Compared with single-target search, this setting requires the agent to coordinate navigation and exploration across multiple candidate regions.

\noindent{}FlowSeek dynamically updates its search priorities based on accumulated observations, allowing the robot to switch between landmarks and continue searching after discovering
individual targets. The additional trajectories illustrate how the proposed framework integrates landmark selection, online navigation, and target discovery throughout the exploration
process.

% ==============================================
% FIGURE S2: MULTI-TARGET TRAJECTORIES
% Insert 3--5 FlowSeek trajectory images here.
% ==============================================

\paragraph{Qualitative Analysis.}
The additional trajectory visualizations
complement the success rate, path length ratio,
and collision statistics reported in the main
paper. They provide a qualitative illustration
of how FlowSeek coordinates landmark-guided
exploration with adaptive trajectory execution.

\noindent{} In particular, the single-target examples
illustrate navigation toward a designated
search objective, while the multi-target
examples demonstrate the continued interaction
between target discovery and landmark
re-selection. Together, these results provide
additional insight into the behavior of FlowSeek
under different active search objectives.

\paragraph{Impact of Progress and Uncertainty Terms.}

\begin{table}[!h]
\centering
\footnotesize
\setlength{\tabcolsep}{3.5pt}
\renewcommand{\arraystretch}{1.1}
\caption{\textbf{Ablation of the progress term and the uncertainty criteria} (single target,
budget $T{=}600$). $^{*}$Same as the full model: the progress term does not affect landmark
selection.}
\label{tab:ablation_unc}
\begin{tabular}{@{}l cccc@{}}
\toprule
Configuration & SR (\%)$\uparrow$ & LSA (\%)$\uparrow$ & MPLR$\downarrow$ & MCN$\downarrow$ \\
\midrule
\textbf{Full model}       & \textbf{90} & \textbf{90.32}   & \textbf{1.14} & \textbf{1.80} \\
w/o progress              & 61 & 90.32$^{*}$ & 1.98 & 3.92 \\
w/o local uncertainty     & 76 & 84.00       & 1.81 & 6.99 \\
w/o diffusion uncertainty & 77 & 84.00       & 1.80 & 6.90 \\
\bottomrule
\end{tabular}
\end{table}

Table~\ref{tab:ablation_unc} isolates the progress term of $J$ and the two uncertainty criteria
of the LSM. Removing progress leaves LSA unchanged, since it only scores trajectories, but SR
falls from 90\% to 61\% while MPLR and MCN rise sharply (1.14$\to$1.98 and 1.80$\to$3.92): without
an explicit pull toward the goal, routes turn into detours. Removing either uncertainty criterion
lowers LSA from 90.32\% to 84.00\% and SR to 76--77\%, and MCN nearly quadruples (to about 7),
which we attribute to poorer landmark choices leading to harder, more obstructed routes. Local
and diffusion-based curiosity thus contribute almost equally to reliable landmark selection.

\section*{Meta Reinforcement Learning and Comparison with MetaDiffuser}
\label{sec:metadiffuser_comparison}
Meta-RL trains agents on a distribution of tasks so that they adapt quickly to new ones, through gradient-based fine-tuning~\cite{finn2017model}, recurrent memory~\cite{duan2016rl}, or inferred latent task variables~\cite{rakelly2019efficient,zintgraf2019varibad}. Offline meta-RL learns the meta-policy from fixed multi-task datasets~\cite{mitchell2021offline,dorfman2021offline}, and recent work casts it as conditional generative modeling: MetaDiffuser conditions a diffusion planner on a learned task context~\cite{ni2023metadiffuser}, and Meta-DT conditions a transformer on a context-aware world model and a self-generated prompt~\cite{wang2024meta}. These methods generalize to unseen tasks drawn from the training task family, such as changes in reward or dynamics, but they infer the task from context or adaptation data collected in the test task, and they do not decide which target to pursue during deployment. A related line of work decides \emph{when} to replan online. RDM~\cite{zhou2023adaptive} uses a
diffusion planner's own likelihood of the executing plan to decide whether to repair it locally or regenerate it. However, the model stays fixed after offline training; the learned policies are deployed in the environments and task families used for training, and every replanned trajectory aims at the same given goal with no mechanism of adaptive target selection based on target feasibility. The Replanning trigger also relies solely on the likelihood of a model that may not represent the current task well. In contrast, FlowSeek triggers replanning from observed feasibility, adapts the flow online through meta-context and observation-guided correction inspired by Doob's h-transform, and re-selects the landmark when the goal itself proves unpromising.

\noindent{}To further evaluate the effectiveness of FlowSeek, we compare our framework against a MetaDiffuser-inspired baseline augmented with a goal prior. The baseline incorporates a diffusion-based trajectory generation mechanism with meta-context conditioning, providing an additional comparison with adaptive generative planning approaches.

\begin{table}[!h]
\centering
\caption{Comparison with the MetaDiffuser-inspired
baseline under single-target search ($T=600$).
Higher SR and LSA are better, while lower
MPLR and MCN are preferred.}
\label{tab:metadiffuser_comparison}
\resizebox{\columnwidth}{!}{
\begin{tabular}{lcccc}
\toprule
\textbf{Method} &
\textbf{SR$\uparrow$} &
\textbf{LSA$\uparrow$} &
\textbf{MPLR$\downarrow$} &
\textbf{MCN$\downarrow$} \\
\midrule
FlowSeek (Full) &
\textbf{90.00\%} &
\textbf{90.32\%} &
\textbf{1.14} &
\textbf{1.80} \\
MetaDiffuser-inspired + Goal Prior &
56.00\% &
56.00\% &
1.16 &
226.85 \\
\bottomrule
\end{tabular}
}
\end{table}
\noindent{}We evaluate both methods under the single-target
search setting with an exploration budget of
$T=600$. Performance is measured using success
rate (SR), landmark selection accuracy (LSA),
mean path length ratio (MPLR), and mean collision
number (MCN). The results are summarized in
Table~\ref{tab:metadiffuser_comparison}.

\paragraph{Results and Analysis.}
As shown in Table~\ref{tab:metadiffuser_comparison},
FlowSeek substantially outperforms the
MetaDiffuser-inspired baseline in target
discovery and collision avoidance. Specifically,
FlowSeek achieves a success rate of $90.00\%$,
compared with $56.00\%$ for the baseline,
representing an improvement of $34$ percentage
points.

\noindent{}The difference is particularly pronounced
in collision frequency. FlowSeek reduces
the mean collision number from $226.85$
to $1.80$, corresponding to a reduction
of approximately $99.2\%$. This result
highlights the importance of explicitly
evaluating trajectory feasibility and
incorporating execution feedback into
the navigation process.

\noindent{}In terms of path efficiency, FlowSeek
achieves an MPLR of $1.14$, compared
with $1.16$ for the baseline. Although
the difference is relatively small,
FlowSeek simultaneously achieves a
substantially higher success rate and
significantly fewer collisions.

\noindent{}Overall, these results suggest that
meta-conditioned trajectory generation
alone is insufficient for reliable
underwater active search. By combining
landmark-guided exploration, multi-trajectory
feasibility evaluation, and online
adaptation, FlowSeek achieves more robust
navigation under the evaluated conditions.

\section*{Results with Marine Archeological Object as Targets}
\begin{table}[!h]
\centering
\footnotesize
\setlength{\tabcolsep}{3.5pt}
\renewcommand{\arraystretch}{1.1}
\caption{\textbf{FlowSeek on the archaeological target set} (single target, budget $T{=}600$
).}
\label{tab:archaeo}
\begin{tabular}{@{}l cccc@{}}
\toprule
Target set & SR (\%)$\uparrow$ & LSA (\%)$\uparrow$ & MPLR$\downarrow$ & MCN$\downarrow$ \\
\midrule
Standard targets       & 90.00 & 90.32 & 1.14 & 1.80 \\
Archaeological targets & 60.71 & 85.71 & 1.30 & 15.61 \\
\bottomrule
\end{tabular}
\end{table}
\noindent{}To test FlowSeek on targets that resemble its intended application, we evaluate it on an archeological target set that consists of Runis, Robots. Table~\ref{tab:archaeo} shows that FlowSeek finds the target in 60.71\% of the trials, with a
landmark selection accuracy of 85.71\% and a path length only 30\% above that of the optimal planner (MPLR 1.30), so its landmark reasoning and trajectory generation remain effective on this set. The higher collision count (MCN 15.61) points to cluttered geometry around archeological sites as the main remaining challenge.

\section*{Hyperparameter Details}
\label{sec:hyperparameters}

We provide the implementation parameters of FlowSeek in tables~\ref{tab:all_hyperparameters},~\ref{tab:hyperparameters_cd},~\ref{tab:hyperparameters_g},~\ref{tab:hyperparameters_h},~\ref{tab:hyperparameters_k},~\ref{tab:hyperparameters_ef},~\ref{tab:hyperparameters_ij}
including target recognition, landmark selection,
trajectory generation, online adaptation, and
navigation feasibility evaluation. Unless otherwise
specified, the values correspond to the configurations
implemented in our experimental code.

\begin{table*}[t]
\centering
\footnotesize
\setlength{\tabcolsep}{5pt}
\renewcommand{\arraystretch}{1.05}
\caption{Implementation hyperparameters of FlowSeek: Visual recognition and candidate scoring.}
\label{tab:all_hyperparameters}
\begin{tabular}{p{0.30\textwidth}p{0.18\textwidth}p{0.42\textwidth}}
\toprule
\textbf{Parameter} & \textbf{Value} & \textbf{Description}\\
\midrule
\multicolumn{3}{l}{\textbf{A. Visual Target Recognition}}\\
\midrule
Visual encoder & DINOv2-small & Pretrained image feature extractor\\
Target classes & 5 & Fish, mollusk, garbage, human, reptiles\\
Landmark classes & 3 & Corals, ruins, plants\\
Classifier & Logistic regression & DINOv2 feature classifier\\
Feature batch size & 16 & Image encoding batch size\\
Classifier max iterations & 3000 & Logistic regression optimization limit\\
Classifier random seed & 42 & Reproducibility\\

\multicolumn{3}{l}{\textbf{B. Target Candidate Scoring}}\\
\midrule
$\lambda_L$ & 0.005 & Local uncertainty weight\\
$\lambda_D$ & 0.005 & Diffusion uncertainty weight\\
$\lambda_C$ & 0.005 & Coverage weight\\
$k_{\mathrm{NN}}$ & 10 & Nearest observed candidates\\
$N_{\mathrm{diff}}$ & 5 & Stochastic encoding samples\\
Initial coverage & 1.0 & Coverage before first selection\\

\bottomrule
\end{tabular}
\end{table*}

\begin{table*}[t]
\centering
\footnotesize
\setlength{\tabcolsep}{5pt}
\renewcommand{\arraystretch}{1.05}
\caption{Implementation hyperparameters of FlowSeek: Landmark selection and conditional rectified flow.}
\label{tab:hyperparameters_cd}
\begin{tabular}{p{0.30\textwidth}p{0.18\textwidth}p{0.42\textwidth}}
\toprule
\textbf{Parameter} & \textbf{Value} & \textbf{Description}\\
\midrule
\multicolumn{3}{l}{\textbf{C. Landmark Selection Module}}\\
\midrule
Landmark posterior weight & 0.78 & Target relevance contribution\\
Landmark novelty weight & 0.18 & Exploration novelty contribution\\
Landmark cost weight & 0.04 & Distance penalty\\
Distance normalization & 200 & Landmark travel cost scaling\\
Background comparison factor & 0.55 & Landmark selection criterion\\
Background prior & 0.12 & Initial background probability\\
Negative evidence decay & 0.30 & Landmark posterior reduction\\
Landmark search radius & 11.0 & Landmark neighborhood radius\\

\multicolumn{3}{l}{\textbf{D. Conditional Rectified Flow}}\\
\midrule
Trajectory horizon $H$ & 20 & Number of predicted 3D waypoints\\
Candidate trajectories $K$ & 8 & Flow samples per planning step\\
Integration steps & 8 & Flow integration discretization\\
Hidden dimension & 256 & Velocity-field network width\\
Obstacle slots & 8 & Local obstacle conditioning points\\
CS context dimension & 2 & Traversability context features\\
Meta-context dimension & 64 & Auxiliary meta representation\\
Position normalization & 100 & Input coordinate scaling\\
Trajectory normalization & 35 & Relative trajectory scaling\\
Generator seed & 2026 & Random initialization\\

\bottomrule
\end{tabular}
\end{table*}

\begin{table*}[t]
\centering
\footnotesize
\setlength{\tabcolsep}{5pt}
\renewcommand{\arraystretch}{1.05}
\caption{Implementation hyperparameters of FlowSeek: Trajectory feasibility and meta-trajectory guidance.}
\label{tab:hyperparameters_ef}
\begin{tabular}{p{0.30\textwidth}p{0.18\textwidth}p{0.42\textwidth}}
\toprule
\textbf{Parameter} & \textbf{Value} & \textbf{Description}\\
\midrule
\multicolumn{3}{l}{\textbf{E. Trajectory Feasibility Scoring}}\\
\midrule
$w_p$ & 0.50 & Goal progress reward\\
$w_n$ & 0.23 & Trajectory novelty reward\\
$w_r$ & 0.28 & Collision risk penalty\\
$w_l$ & 0.03 & Path length penalty\\
$w_s$ & 0.02 & Smoothness penalty\\
Progress scale & 25 & Progress normalization\\
Length scale & 80 & Path length normalization\\
Smoothness scale & 30 & Smoothness normalization\\
Risk evaluation radius & 5.5 & Local collision-risk estimation\\
Hard risk threshold & 0.72 & Hard trajectory penalty trigger\\
Hard penalty & $-1.0$ & Penalty for high-risk trajectories\\
Confidence weight & 0.25 & Learned path confidence contribution\\

\multicolumn{3}{l}{\textbf{F. Meta-Trajectory Guidance}}\\
\midrule
Meta safety weight & 0.10 & Predicted safety contribution\\
Meta reward weight & 0.05 & Predicted reward contribution\\
Dynamics error weight & 0.06 & Prediction error penalty\\
Meta reward scale & 8.0 & Reward normalization\\
Dynamics error scale & 4.0 & Error normalization\\

\bottomrule
\end{tabular}
\end{table*}

\begin{table*}[t]
\centering
\footnotesize
\setlength{\tabcolsep}{5pt}
\renewcommand{\arraystretch}{1.05}
\caption{Implementation hyperparameters of FlowSeek: Online adaptation.}
\label{tab:hyperparameters_g}
\begin{tabular}{p{0.30\textwidth}p{0.18\textwidth}p{0.42\textwidth}}
\toprule
\textbf{Parameter} & \textbf{Value} & \textbf{Description}\\
\midrule
\multicolumn{3}{l}{\textbf{G. Online Adaptation}}\\
\midrule
Flow update interval & 5 & Execution steps between updates\\
Flow update learning rate & $2\times10^{-5}$ & Online optimizer learning rate\\
Gradient steps & 3 & Updates per adaptation event\\
Online weight decay & $10^{-6}$ & Online adaptation regularization\\
Residual adapter hidden size & 64 & Learned velocity correction network\\
Doob guidance strength & 0.10 & Experiment configuration value\\
Doob guidance radius & 9.0 & Feedback influence radius\\
GRU feature dimension & 8 & Local observation features\\
GRU hidden dimension & 64 & Recurrent hidden representation\\
GRU context dimension & 2 & Predicted environmental context\\
Context history length & 10 & Recent traversability observations\\

\bottomrule
\end{tabular}
\end{table*}

\begin{table*}[t]
\centering
\footnotesize
\setlength{\tabcolsep}{5pt}
\renewcommand{\arraystretch}{1.05}
\caption{Implementation hyperparameters of FlowSeek: Navigation and replanning.}
\label{tab:hyperparameters_h}
\begin{tabular}{p{0.30\textwidth}p{0.18\textwidth}p{0.42\textwidth}}
\toprule
\textbf{Parameter} & \textbf{Value} & \textbf{Description}\\
\midrule
\multicolumn{3}{l}{\textbf{H. Navigation and Replanning}}\\
\midrule
Sensing radius & 11.5 & Local observation range\\
Robot speed & 0.82 & Maximum movement per execution step\\
Execution horizon & 6 & Planned short-horizon execution\\
Goal reached radius & 4.0 & Landmark arrival tolerance\\
Target verification radius & 3.0 & Target discovery tolerance\\
Candidate interrupt threshold & 0.14 & Candidate interruption criterion\\
Minimum candidate relevance & 0.50 & Candidate relevance requirement\\
Direct path risk threshold & 0.34 & Direct approach safety threshold\\
Blocked plan risk threshold & 0.34 & Replanning safety criterion\\
Verification stall steps & 65 & Target verification stall limit\\
Maximum verification steps & 150 & Candidate verification budget\\
Verification progress epsilon & 0.75 & Minimum verification progress\\
Candidate retry cooldown & 150 & Retry suppression interval\\
Confidence threshold & 0.50 & Confidence gate threshold\\
Confidence attempts & 5 & Maximum confidence attempts\\
Confidence goal cooldown & 30 & Goal reconsideration delay\\
Minimum quality progress & 0.05 & Quality gate progress threshold\\
Minimum quality novelty & 0.10 & Quality gate novelty threshold\\
Minimum quality distance & 0.50 & Quality gate distance threshold\\
Obstacle belief merge radius & 2.5 & Local obstacle point merging\\

\bottomrule
\end{tabular}
\end{table*}

\begin{table*}[t]
\centering
\footnotesize
\setlength{\tabcolsep}{5pt}
\renewcommand{\arraystretch}{1.05}
\caption{Implementation hyperparameters of FlowSeek: Offline and joint training.}
\label{tab:hyperparameters_ij}
\begin{tabular}{p{0.30\textwidth}p{0.18\textwidth}p{0.42\textwidth}}
\toprule
\textbf{Parameter} & \textbf{Value} & \textbf{Description}\\
\midrule
\multicolumn{3}{l}{\textbf{I. Offline Flow Training}}\\
\midrule
Training map profiles & 4 & Sparse, dense, and transition maps\\
Samples per map & 500 & CS-flow training default\\
Epochs per map & 12 & CS-flow training epochs\\
Batch size & 96 & Offline training batch size\\
Learning rate & $2\times10^{-3}$ & CS-flow optimizer\\
Weight decay & $10^{-5}$ & Offline optimizer regularization\\
Training seed & 2026 & Random seed\\

\multicolumn{3}{l}{\textbf{J. Joint GRU--Flow Training}}\\
\midrule
Flow learning rate & $5\times10^{-4}$ & Joint training flow optimizer\\
GRU learning rate & $5\times10^{-5}$ & Joint training recurrent optimizer\\
$\lambda_{\mathrm{GRU}}$ & 1.0 & Dynamics prediction loss weight\\
$\lambda_{\mathrm{length}}$ & 0.10 & Excess trajectory length loss\\
$\lambda_{\mathrm{smooth}}$ & 0.05 & Directional smoothness loss\\
$\lambda_{\mathrm{obstacle}}$ & 0.20 & Local obstacle clearance loss\\
$\lambda_{\mathrm{progress}}$ & 0.05 & Endpoint progress loss\\
GRU epochs & 20 & Standalone GRU training default\\
Flow epochs & 30 & Joint flow training default\\
Samples per map & 300 & Joint training data collection\\
Training batch size & 96 & Joint optimization batch size\\
Training history window & 10 & Observation sequence length\\

\bottomrule
\end{tabular}
\end{table*}

\begin{table*}[t]
\centering
\footnotesize
\setlength{\tabcolsep}{5pt}
\renewcommand{\arraystretch}{1.05}
\caption{Implementation hyperparameters of FlowSeek: Evaluation protocol.}
\label{tab:hyperparameters_k}
\begin{tabular}{p{0.30\textwidth}p{0.18\textwidth}p{0.42\textwidth}}
\toprule
\textbf{Parameter} & \textbf{Value} & \textbf{Description}\\
\midrule
\multicolumn{3}{l}{\textbf{K. Evaluation Protocol}}\\
\midrule
Exploration budget & 300, 600 & Main experimental budgets\\
Default evaluation budget & 600 & Batch evaluation configuration\\
Test map profile & Random test & Unseen environment generation\\
Evaluation seeds & 100--199 & 100 random test seeds\\
Single-target setting & 1 target & Single-object search\\
Multi-target setting & Multiple & Multi-object active search\\
\bottomrule
\end{tabular}
\end{table*}

\section*{LLM Usage Statement}
LLMs were used solely to assist with grammar checking, phrasing refinement, and improving the readability of the manuscript. All research ideas, experimental designs, code implementations, and analyses were conceived and executed entirely by the authors. The authors take full responsibility for the accuracy, integrity, and originality of the final text.

\section*{Computation Resource}
Experiments were conducted on a shared GPU computing
cluster running Rocky Linux 9. Each job was allocated
an NVIDIA RTX A6000 GPU shard with 8 GB of GPU memory,
4 CPU cores, and 16 GB of system memory. %The maximum wall-clock time per job was 12 hours.

%\clearpage

\end{document}